%% file: sn-article.tex
\AddToHook{package/hyperref/before}{\RequirePackage{float}}
\documentclass[pdflatex,sn-nature]{sn-jnl}%

\usepackage{graphicx}%
\usepackage{placeins}%
\usepackage{multirow}%
\usepackage{amsmath,amssymb,amsfonts}%
\usepackage{amsthm}%
\usepackage[title]{appendix}%
\usepackage{xcolor}%
\usepackage{textcomp}%
\usepackage{manyfoot}%
\usepackage{booktabs}%
\usepackage{longtable}%
\usepackage{algorithm}%
\usepackage{algorithmicx}%
\usepackage{algpseudocode}%
\usepackage{listings}%
\usepackage{hyperref}%
\usepackage{url}%
\usepackage{makecell}
\usepackage{lineno}

\usepackage[normalem]{ulem}

\DeclareRobustCommand{\del}[1]{}

\theoremstyle{thmstyleone}%
\theoremstyle{thmstyletwo}%
\theoremstyle{thmstylethree}%

\begin{document}

\title[Fractal learning across spatial scales]{Fractal learning resolves tumor microenvironments across spatial scales}

\newcommand{\authorroles}{Co-first authors.\quad \textsuperscript{$\ddagger$}Joint senior authors.}
\author[1]{\fnm{Song} \sur{Wang}}\equalcont{\authorroles}
\author[2]{\fnm{Konstantinos} \sur{Tsingas}}\equalcont{\authorroles}
\author[3]{\fnm{Mufan} \sur{Qiu}}
\makeatletter
\g@addto@macro\artauthors{\def\authorsep{\\}}
\makeatother
\author*[2]{\fnm{Qi} \sur{Long}\textsuperscript{$\ddagger$}}\email{qlong@pennmedicine.upenn.edu}
\author*[3]{\fnm{Tianlong} \sur{Chen}\textsuperscript{$\ddagger$}}\email{tianlong@cs.unc.edu}

\affil[1]{\orgdiv{Department of Computer Science}, \orgname{University of Central Florida},
  \orgaddress{Orlando, Florida, USA}}
\affil[2]{\orgdiv{Department of Biostatistics, Epidemiology and Informatics},
  \orgname{Perelman School of Medicine, University of Pennsylvania},
  \orgaddress{Philadelphia, Pennsylvania, USA}}
\affil[3]{\orgdiv{Department of Computer Science},
  \orgname{University of North Carolina at Chapel Hill},
  \orgaddress{Chapel Hill, North Carolina, USA}}

\abstract{Multiplexed imaging captures the molecular heterogeneity of complex tissue structures across biological scales. Most computational methods depend on cell segmentation or analyze tissue at a single scale, obscuring how fine molecular patterns relate to broader spatial neighborhoods and tissue phenotypes. Here we present FractalTME, a segmentation-free, self-supervised generative model that uses fractal learning to recursively reconstruct nested image regions, linking subcellular distributions to local tissue architecture. Across four imaging mass cytometry and CODEX cohorts comprising 1,247 clinically annotated patients, FractalTME recovered withheld protein markers more accurately than state-of-the-art image encoders, while its representations enhanced the prediction of cell, spatial niche, and patient-level phenotypes. In breast cancer, FractalTME identified HER2-rich local microenvironments associated with shorter overall survival, including in clinically HER2-negative, PAM50 Luminal A tumors. FractalTME offers a multiscale framework for decoding tumor tissue landscapes directly from high-dimensional spatial proteomics data.}


\maketitle

\section*{Main}

The tumor microenvironment (TME) is organized across scales, from individual proteins within cells to the cellular neighborhoods and tissue compartments they form. Tumors that share similar clinical phenotypes or molecular subtypes can differ in spatial organization and function, which has been associated with differential prognosis and response to treatment \cite{binnewies2018time,danenberg2022metabric,wang2023spatial,desouza2024multiplex}. Retaining the spatial context of the tumor is therefore critical to translating high-dimensional tissue measurements into clinically actionable biomarkers.

Multiplexed imaging technologies such as imaging mass cytometry (IMC), co-detection by indexing (CODEX) and multiplexed ion beam imaging (MIBI) measure dozens of proteins in intact tissue at subcellular resolution \cite{giesen2014imc,goltsev2018codex,angelo2014mibi}. Across cancer types, these platforms have revealed recurrent cell states and spatial neighborhoods that bulk proteomics cannot resolve \cite{karimi2023brain,sorin2023lung,schurch2020crc}. Standard computational pipelines segment each image into cells, aggregate marker intensity within cell boundaries, and analyze the resulting phenotypes and their spatial relationships \cite{schapiro2017histocat,windhager2023workflow}. Deep-learning segmentation has improved automation \cite{greenwald2022wholecell}, but downstream measurements depend on boundary accuracy and can only enable single-cell analyses \cite{bruhns2025segmentationerror}.

An alternative modeling approach is to learn directly from multiplexed pixels. Image-based models can retain subcellular morphology and marker topology while avoiding segmentation during pretraining. However, these models do not explicitly link local molecular patterns to broader tissue organization. Fractal geometry captures part of how cancer tissue is organized across scales; tumor vasculature and tissue boundaries are examples of scale-dependent structures that distinguish diseased from normal tissue \cite{baish2000fractals}. Fractals are generated by applying one rule repeatedly at progressively finer resolution. Applied to multiplexed images, this principle allows a model to represent each region in the context of the region that contains it, connecting local microenvironments to overall tissue architecture.

Fractal generative models implement this principle for natural images, generating fine pixels recursively from coarse image structure \cite{li2025fractal}. Related self-supervised models have begun to learn directly from multiplexed data. CANVAS applies masked image modeling to IMC fields without cell segmentation \cite{tan2025canvas}, VirTues learns marker-aware representations across molecular, cellular and tissue scales \cite{wenckstern2025virtues}, and KRONOS is pretrained across a large corpus of spatial proteomics platforms and tissues \cite{shaban2025kronos}. Complementary spatial omics methods such as COVET and ENVI use local molecular covariance to represent cell niches and infer unmeasured features across modalities \cite{haviv2025covariance}. To our knowledge, none of these methods for representation learning of spatial proteomics data aligns molecular patterns with native tissue context through explicit recursive hierarchies.

Building on fractal learning, we introduce FractalTME, a self-supervised framework that applies a recursive hierarchy of generative modules to nested regions of multiplexed tissue images. Coarser modules inform progressively finer reconstructions, coupling tissue context to local molecular and pixel-level variation. For downstream analyses, the spatial token grid of the top module is mapped or pooled to the unit each task requires, from single cells to whole patients. We trained cohort-specific encoders on IMC and CODEX images of breast, brain, lung and colorectal tumors. The four cohorts included 1,247 patients with clinical annotations. We evaluated the learned representations on molecular, spatial and patient-level prediction. We then used representations of tissue microenvironments to identify spatial states associated with survival outcomes in breast cancer patient subgroups.

\begin{figure}[!tbp]
\centering
\includegraphics[width=0.99\linewidth,height=0.62\textheight,keepaspectratio]{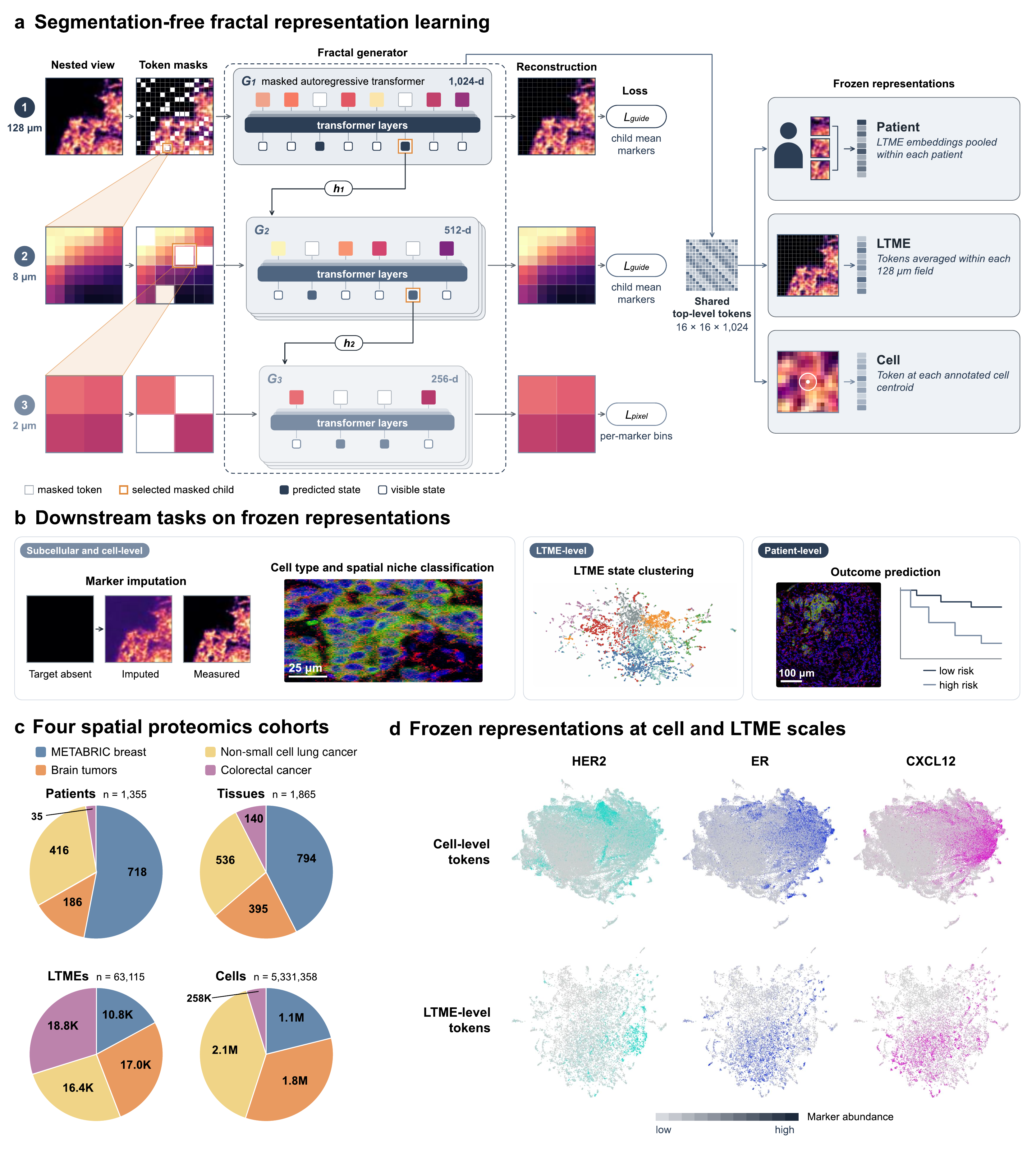}
\caption{\textbf{FractalTME learns segmentation-free representations of multiplexed tissue images across spatial scales.} \textbf{a,} The recursive fractal framework, illustrated for a local tumor microenvironment (LTME) tile from the METABRIC cohort. The tile is partitioned into nested regions at three representative levels, and white squares denote regions masked at random during self-supervised training. At each level, a masked autoregressive module reconstructs the masked regions using context from the level above. The encoder is frozen after training, and its top-level spatial tokens provide representations at three scales. Cell representations are the tokens at annotated cell positions, LTME representations are the mean of the tokens within each tile, and patient representations are the mean of the LTME representations across each patient's tiles. \textbf{b,} Marker reconstruction with a task-adapted model and spatial, LTME-state and patient-level analyses with frozen representations. \textbf{c,} The four cohorts comprised 1,355 imaged patients and 1,865 tissue samples. Clinical annotations were available for 1,247 patients, and 1,743 regions entered preprocessing (Supplementary Table S1a). \textbf{d,} UMAP projections of 100,000 sampled cell tokens and 10,815 pooled LTME representations from METABRIC, colored by marker abundance (HER2 clone D8F12, ER and CXCL12).}
\label{fig:image1}
\end{figure}

\section*{Results}

\subsection*{1. Fractal learning links molecular and tissue organization across scales}

FractalTME learns a hierarchical representation of local tumor microenvironment (LTME) tiles, in which each image channel represents a molecular marker (Fig.~1a). The model partitions each LTME tile into nested views and applies the same generative module at each level. Each module reconstructs randomly masked subregions from their visible context and from the enclosing region, then passes the masked subregions to the next, finer module, down to individual pixels. Subcellular marker distributions are therefore embedded in the context of the surrounding tissue, without cell segmentation.

The top module outputs a $16\times16$ grid of 1,024-dimensional spatial tokens. We mapped these tokens to annotated cell coordinates, averaged them within each LTME, or pooled LTME embeddings within patients to obtain cell-, LTME- and patient-level representations (Fig.~1a,b). All three representations are derived from the same tokens and differ only in how the tokens are spatially assigned and pooled (Fig.~1d). The finer modules shape the shared tokens during training through the recursive reconstruction objective.

We trained separate self-supervised encoders on IMC data from breast, brain and lung tumors and on CODEX data from colorectal tumors. The four cohorts included 1,247 patients with paired clinical data and panels of 18--57 markers (Fig.~1c) \cite{danenberg2022metabric,karimi2023brain,sorin2023lung,schurch2020crc}. We then evaluated the encoders on molecular marker reconstruction and, with each encoder frozen, on phenotype prediction from the cell to the patient level.

\subsection*{2. FractalTME reconstructs masked protein markers}

Multiplexed panels often do not include every protein of interest because of antibody availability, panel size and limited tissue samples. We therefore asked whether FractalTME could predict an unavailable protein channel, using only the remaining markers and their spatial arrangement. Following the complete-channel masking setting evaluated by VirTues \cite{wenckstern2025virtues}, we trained one shared reconstruction encoder–decoder, initialized from the pretrained FractalTME model, using whole-channel masking across the marker panel (Fig.~2a). During evaluation, each target channel was withheld in turn and reconstructed using its corresponding output head.
Because no target pixels are seen during inference, each prediction is informed by co-occurring marker distributions and tissue context. We evaluated reconstruction performance in METABRIC, which provided 37 protein targets, and focused on five representative targets spanning immune (CD8), chemokine–stromal (CXCL12), receptor (HER2), proliferation (Ki-67) and epithelial (pan-cytokeratin) markers.

\begin{figure}[!tbp]
\centering
\includegraphics[width=0.99\linewidth,height=0.72\textheight,keepaspectratio]{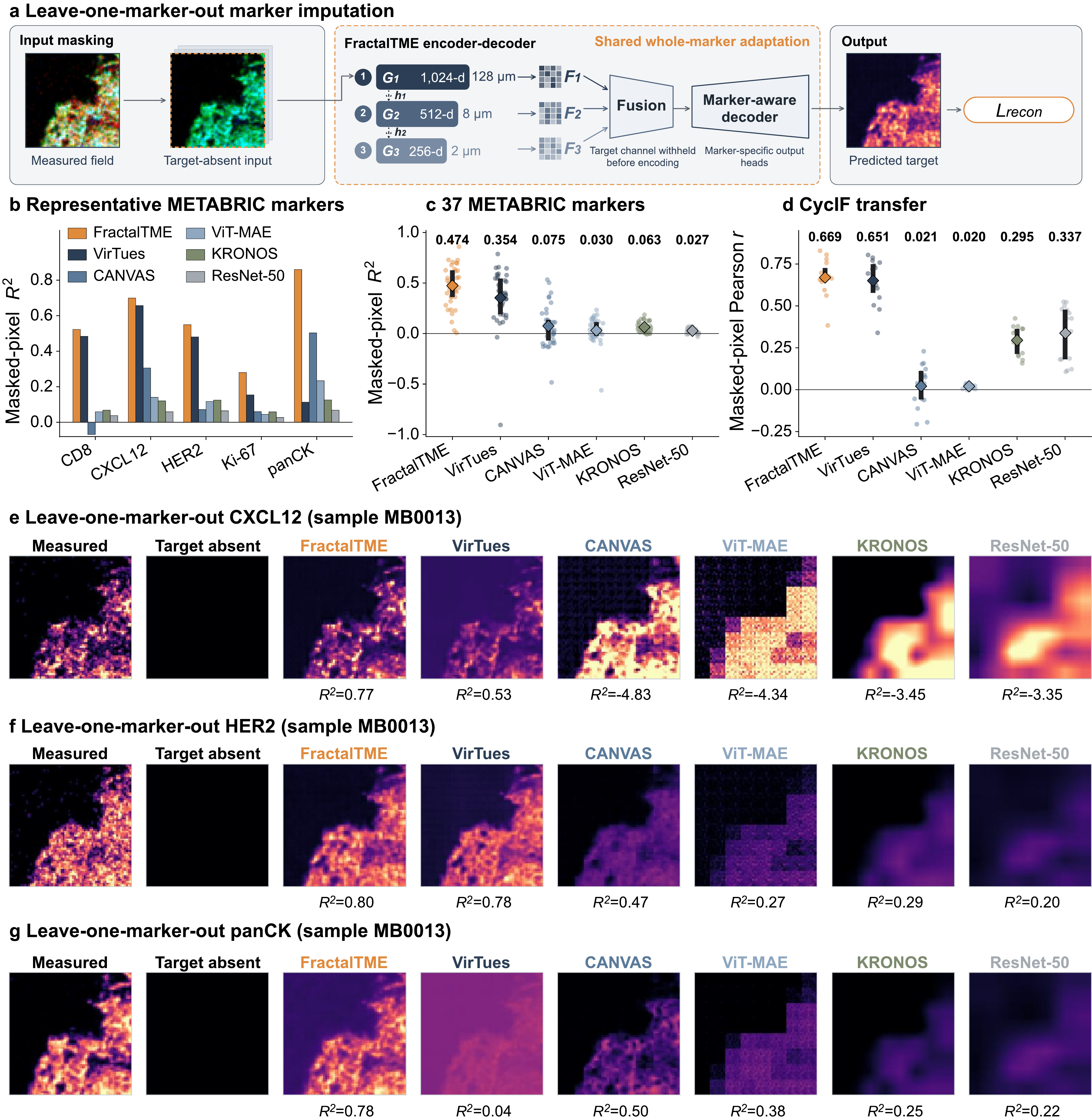}
\caption{\textbf{FractalTME predicts missing protein markers.} \textbf{a,} FractalTME fuses tissue-, niche- and local-scale features in a shared decoder with one prediction head per marker. During reconstruction training, the withheld channel supplies the target for the loss and is absent from the encoder and decoder inputs. The example shows a METABRIC development crop (MB0013\_220). \textbf{b,} Reconstruction accuracy of FractalTME and five comparison encoders (CANVAS, ViT-MAE, VirTues, KRONOS and ResNet-50) for five representative targets in 143 METABRIC patients held out of task-specific adaptation and model selection. \textbf{c,} Reconstruction accuracy across all 37 METABRIC markers; diamonds denote means, black bars the interquartile range and white points the median. All methods used the same patient split, target-absent input and common $64\times64$ scoring grid. \textbf{d,} Reconstruction accuracy for 15 markers shared with an independent CycIF breast cancer cohort, evaluated in 44 held-out patients (3,342 tiles). Five separate CycIF patients were used only to select the final configuration, and no CycIF target was used for fitting or calibration. Pearson correlation is reported because intensity calibration differs between platforms. \textbf{e--g,} Fully masked CXCL12, HER2 and pan-cytokeratin from the same prespecified METABRIC development crop, showing the measured target, zero target input and six reconstructions. Values beneath reconstructions are crop-level masked-pixel $R^2$.}
\label{fig:image3}
\end{figure}

We selected the reconstruction model on a separate development set and evaluated it in 143 METABRIC patients held out of task-specific adaptation and selection. Their images had been included in self-supervised pretraining. Across the five representative targets, FractalTME reached a mean masked-pixel $R^2$ of 0.582, compared with 0.378 for VirTues, the strongest comparator (Fig.~2b). Across all 37 protein markers, FractalTME reconstructed every target most accurately and raised the overall mean $R^2$ from 0.354 for VirTues to 0.474 (Fig.~2c and Supplementary Table~S2). The reconstructions recovered spatially coherent chemokine, receptor and epithelial patterns even though each target channel was absent from the input (Fig.~2e--g).

For cross-platform transfer, we used a separate 15-marker model trained on METABRIC, CRC, Brain and Lung images (Supplementary Table S2c) to impute markers in CycIF images from an independent breast cancer cohort \cite{eng2025spatial}, evaluating 44 held-out patients (3,342 tiles) and 15 markers shared with the METABRIC panel. No CycIF image contributed to training, and five separate CycIF patients were used only to select the final model configuration. FractalTME achieved the highest mean masked-pixel correlation (0.669 versus 0.651 for VirTues) and higher correlations for 8 of the 15 markers (Fig.~2d and Supplementary Table S2), although its advantage varied by target marker.

\subsection*{3. FractalTME decodes phenotypes across cohorts}

To test whether the learned hierarchy captured biologically meaningful variation in the tumor microenvironment, we evaluated the predictive performance of frozen representations from the cell to the patient level. METABRIC provided the broadest molecular and clinical annotation, and the brain, colorectal and lung cohorts supplied complementary cell type, tissue-state and patient phenotypes. We compared six encoders across these tasks (Fig.~3a). The number of evaluable cells in the niche benchmark varied with the spatial coverage of each encoder (Supplementary Table S7a).

\begin{figure}[!tbp]
\centering
\includegraphics[width=0.99\linewidth,height=0.72\textheight,keepaspectratio]{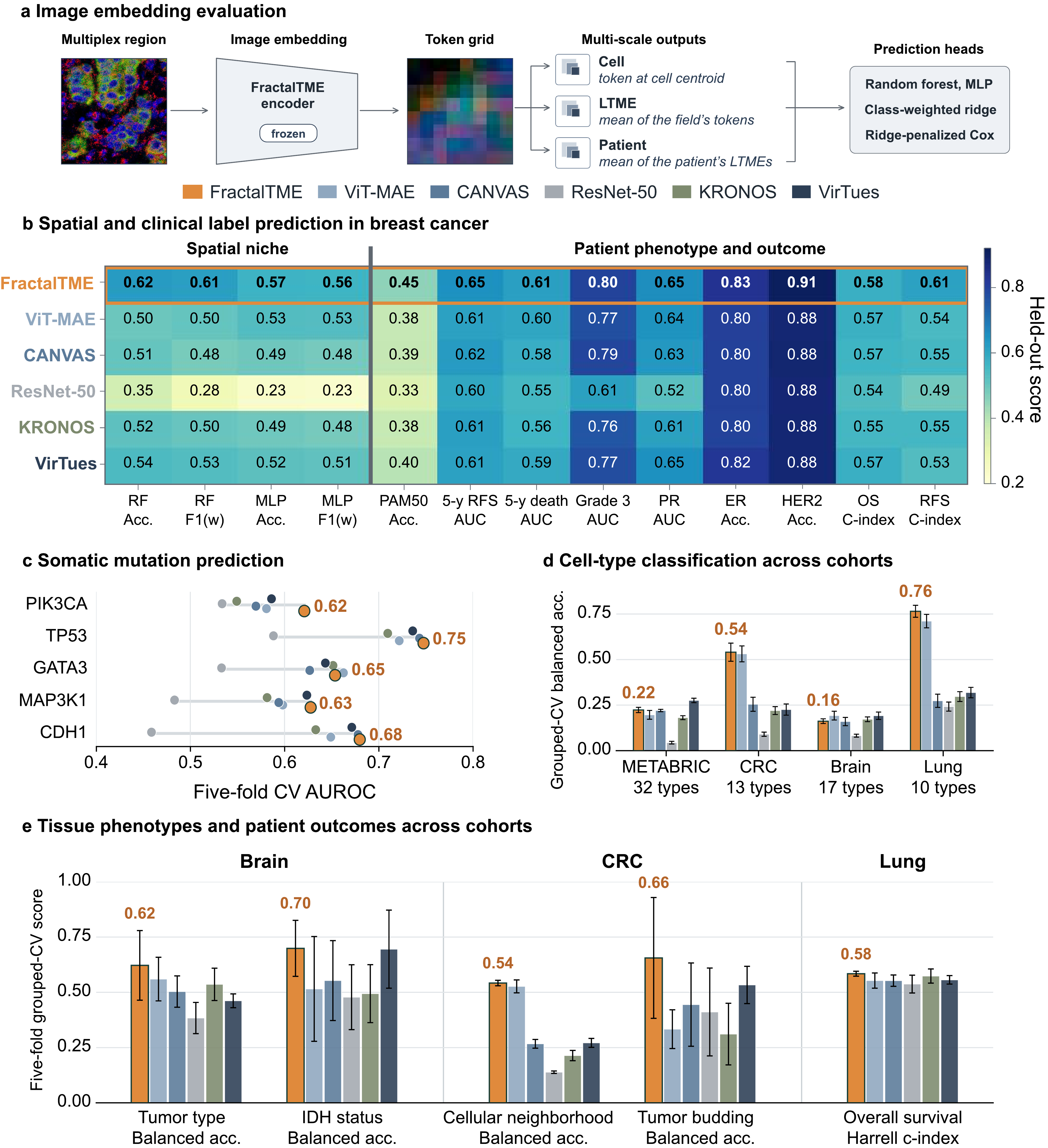}
\caption{\textbf{FractalTME representations capture cellular, spatial and clinical phenotypes.}
\textbf{a,} Frozen image representations were assigned to cells, averaged within LTMEs or aggregated by patient for downstream prediction.
\textbf{b,} METABRIC spatial-niche classification with random forests (RF) and multilayer perceptrons (MLP) on held-out tissue fields, followed by patient-level phenotype and outcome prediction. F1(w) denotes weighted F1. OS and RFS denote overall and recurrence-free survival.
\textbf{c,} Somatic mutation prediction in METABRIC.
\textbf{d,} Cell-type classification with a class-weighted ridge classifier on matched cells (METABRIC and Brain) or fields labeled by dominant cell type (CRC and Lung).
\textbf{e,} Tissue and patient phenotypes in Brain, CRC and Lung. In d and e, bars and error bars show means and s.d. across five folds grouped by patient or sample. Supplementary Tables S7a--S7j give sample sizes, controls and additional endpoints.}
\label{fig:downstream-benchmarks}
\end{figure}

\textbf{FractalTME encodes spatial niches.} We first asked whether the learned representations distinguished ten expert-annotated spatial niches in METABRIC. ViT-MAE provided a single-scale comparison for the multiscale design. On held-out tissue fields, FractalTME achieved the highest niche classification accuracy with both classifiers. Accuracy was 62.3\% for FractalTME versus 49.7\% for ViT-MAE with a random forest and 56.7\% versus 53.4\% with a multilayer perceptron (Fig.~\ref{fig:downstream-benchmarks}b and Supplementary Table S7a).

\textbf{Image representations predict molecular and clinical phenotypes.}
Representations aggregated within each patient supported prediction of tumor phenotype, mutation status, fixed-horizon clinical events and survival. FractalTME ranked first for PAM50 subtype, HER2 status and high tumor grade classification; the model also gave the highest AUROCs for five-year recurrence and mortality, and had the highest mean concordance for METABRIC overall and recurrence-free survival, although overall survival was nearly tied with VirTues (Fig.~\ref{fig:downstream-benchmarks}b). For estrogen receptor (ER) status, accuracy was 83.3\% for FractalTME and 82.3\% for VirTues in the nested comparison. Mutation performance varied by gene (Fig.~\ref{fig:downstream-benchmarks}c), with the clearest FractalTME advantage for PIK3CA and TP53 and small differences for other genes. For CDH1, FractalTME used spatial features from the native token grid. Supplementary Tables S7b and S7i report the classification and survival results, respectively.

\textbf{Cell identity is captured across cancer types.}
We compared cell type prediction in all four cohorts using a fixed class-weighted ridge probe and patient- or sample-grouped folds (Fig.~\ref{fig:downstream-benchmarks}d). FractalTME gave the highest balanced accuracy in colorectal and lung cancer and also led cellular neighborhood prediction in colorectal cancer. VirTues performed best in METABRIC, and VirTues and ViT-MAE were strongest in brain tumors. The released VirTues checkpoint included METABRIC data in its pretraining corpus, so its evaluation on this cohort is in-distribution. Thus, FractalTME preserved cellular and neighborhood identity particularly well in colorectal and lung tissues.

In a separate METABRIC ablation, the full model achieved higher spatial-niche accuracy than a nonrecursive variant with the same top-level encoder architecture. The nonrecursive variant achieved higher mean balanced accuracy for cell phenotypes (\hyperref[fig:ed-recursive-ablation]{Extended Data Fig.~8}).

\textbf{Cohort-specific endpoints reveal complementary strengths.}
Finally, we evaluated tissue and patient annotations native to the brain, colorectal and lung cohorts (Fig.~\ref{fig:downstream-benchmarks}e). FractalTME led tumor-type and IDH classification in brain tumors, neighborhood and tumor-budding classification in colorectal cancer, and overall survival concordance in lung cancer. Other histological, pathological and survival endpoints gave mixed rankings, and paired-bootstrap intervals for these numerical differences included zero (Supplementary Tables S7f--S7j).

\subsection*{4. FractalTME reveals prognostic spatial microenvironments in breast cancers}

\begin{figure}[!t]
\centering
\includegraphics[width=0.99\linewidth,height=0.82\textheight,keepaspectratio]{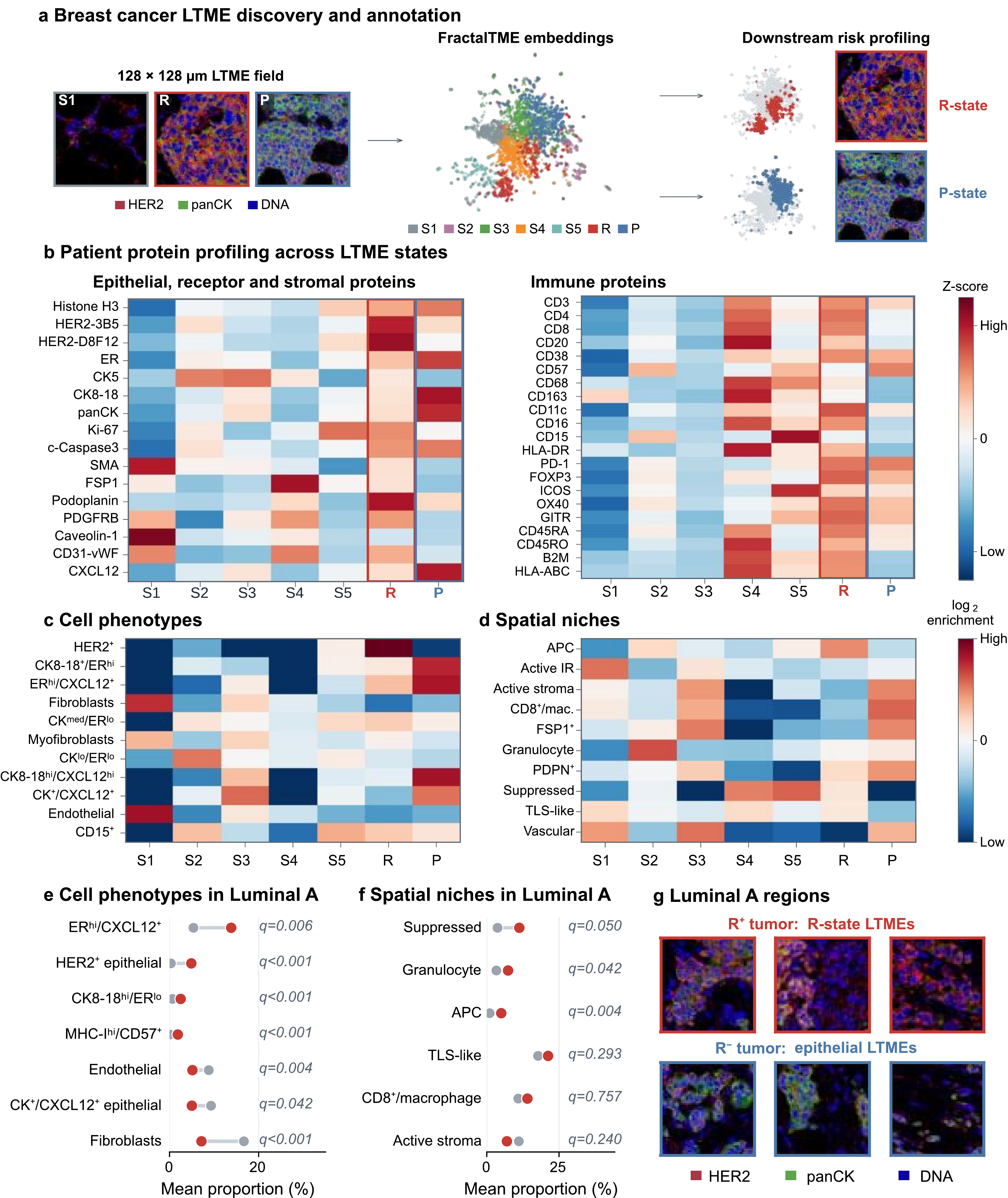}
\caption{\textbf{FractalTME resolves recurrent spatial microenvironment states in breast cancer.} \textbf{a,} Discovery pipeline depicting representative $128\times128~\mu$m METABRIC LTME fields, the UMAP of 9,240 sample-aware frozen LTME embeddings and R- and P-state LTMEs. K-means used no clinical, molecular or outcome labels; receptor and protein annotations were applied only after clustering, and survival was tested independently. \textbf{b,} Patient-balanced cell-level abundance of all 37 protein channels within each state, standardized across states separately for each protein. \textbf{c,d,} Cell-phenotype and spatial niche log$_2$ enrichment relative to the cohort-wide composition. \textbf{e,f,} Cell and niche proportions by R carriage within PAM50 Luminal A tumors. \textbf{g,} Representative Luminal A imaging mass-cytometry crops; HER2, pan-cytokeratin and DNA are colored red, green and blue.}
\label{fig:ltme-atlas}
\end{figure}

Multiplexed imaging has resolved heterogeneous cell states and tissue architectures in breast cancer that are linked to molecular phenotype and patient outcomes \cite{ali2020phenogenomic,jackson2020singlecell,keren2018structured,meyer2025stratification}. To determine whether FractalTME could identify local microenvironmental states that stratify patients even within the same molecular subtype, we averaged frozen representations within each tile, yielding 9,240 LTME embeddings from 587 METABRIC tumors. Unsupervised K-means clustering resolved seven recurrent LTME states (Fig.~\ref{fig:ltme-atlas}a, Extended Data Fig. 1).

After clustering, we labeled two main states using receptor annotations. State R had the highest frequency of HER2 copy-number gain or amplification among its carriers (39.9\%), and, after excluding R, state P had the highest frequency of ER positivity by immunohistochemistry (93.3\%). For both states the cohort median fraction was zero, so we defined R+ and P+ patients as those with at least one LTME assigned to the R or P state, respectively. Carriage therefore indicates the presence of a local tissue state, and a patient could carry either, both or neither. Because R was labeled using HER2 copy-number gain, it does not directly represent clinical HER2 positivity or PAM50 HER2-enriched subtypes, which do not always co-occur \cite{wolff2023her2,parker2009pam50}.

Patient-balanced protein profiles connected the latent states to their local molecular context (Fig.~\ref{fig:ltme-atlas}b). R was relatively enriched for both measured HER2 channels, whereas P showed an ER-high epithelial profile with CK8-18, pan-cytokeratin and CXCL12 enrichment. These profiles were measured directly within the LTMEs and are distinct from the patient-level receptor annotations used for labeling. Both states were distributed across the cohort, and no single patient contributed more than 3.7\% of either state's LTMEs. Mean HER2 intensity within the tissue mask was higher in the 175 cores containing an R LTME than in the 480 R-free cores for both antibody clones (3B5 and D8F12; Mann--Whitney $p<10^{-15}$). In the 15 patients with both R-containing and R-free cores, the R-containing core had higher HER2 in 13 patients for 3B5 (Wilcoxon $p=0.0020$) and 12 for D8F12 ($p=0.030$), consistent with variation in HER2 expression within individual tumors (\hyperref[fig:ed-her2-core-tissue]{Extended Data Fig.~7}).

Cell and niche composition gave a complementary view. R contained HER2$^+$ and CK8-18$^{hi}$/ER$^{lo}$ epithelial cells together with immune and stromal cells, whereas P contained CK8-18$^{hi}$/CXCL12$^{hi}$ and ER$^{hi}$/CXCL12$^+$ epithelial cells within CD8$^+$--macrophage and active-stromal niches (Fig.~\ref{fig:ltme-atlas}c,d). To test whether R carried information beyond receptor status, we examined the 213 PAM50 Luminal A tumors, of which 204 were clinically HER2-negative and all but one were clinically ER-positive. Clinical HER2 positivity was uncommon among R carriers (4 of 44, versus 5 of 169 non-carriers), and all R carriers were clinically ER-positive. At the cell level, R carriers contained more HER2$^+$ epithelial cells than non-carriers (4.9\% versus 0.29\% of all cells) and differed in epithelial, immune and stromal composition (Fig.~\ref{fig:ltme-atlas}e,f); representative tissue fields illustrate this local pattern (Fig.~\ref{fig:ltme-atlas}g). R therefore marks a local HER2-rich microenvironment that is not captured by patient-level receptor status or PAM50 Luminal A subtype, consistent with the intratumoral heterogeneity of HER2 expression \cite{hou2023her2}.

\begin{figure*}[t]
\centering
\includegraphics[width=0.98\textwidth,height=0.80\textheight,keepaspectratio]{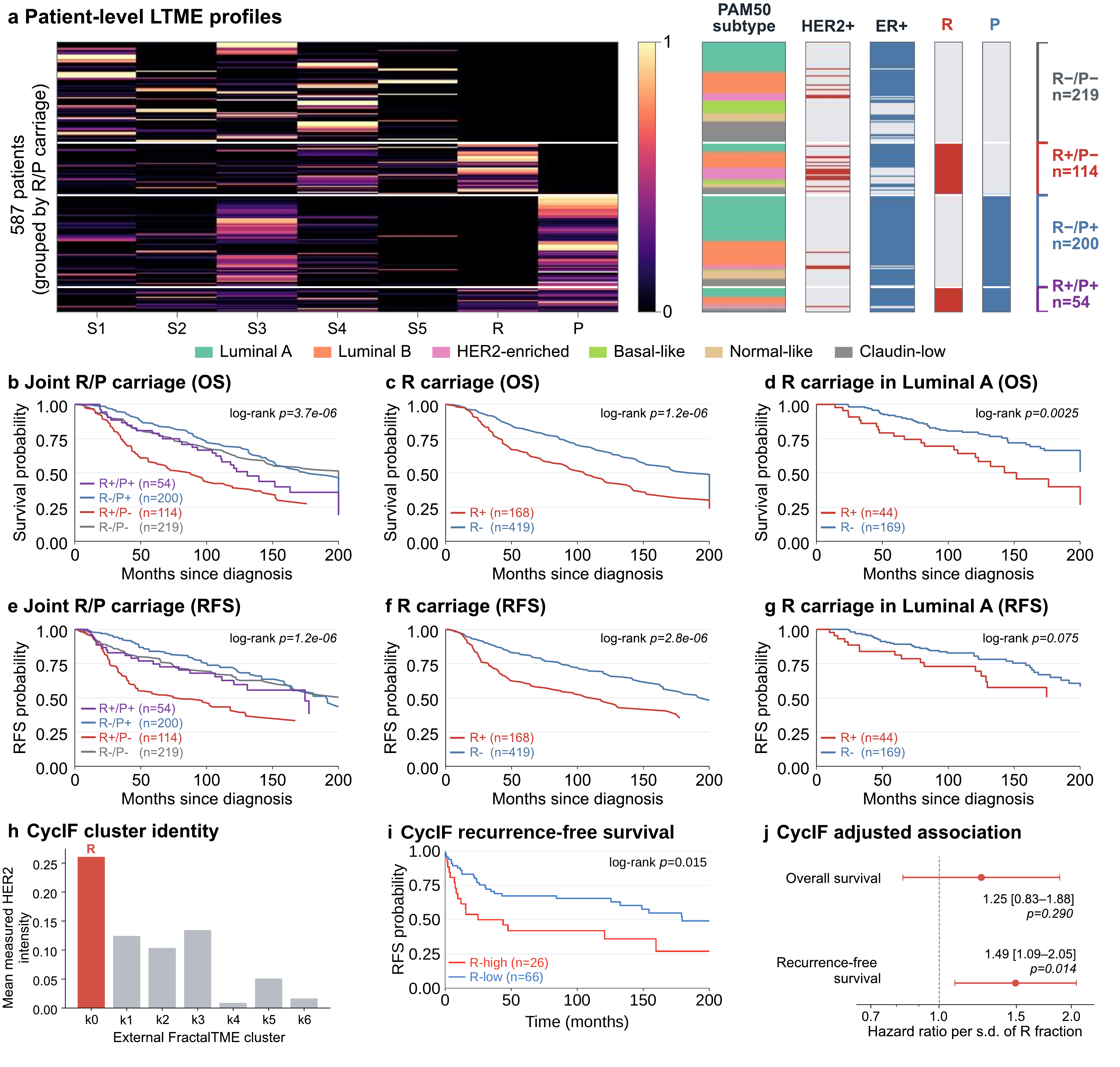}
\caption{\textbf{LTME-state carriage stratifies breast-cancer outcomes.}
\textbf{a,} Patient-level fractions of the seven LTME states, with aligned PAM50
subtype, clinical HER2 and ER status, and R/P carriage for 587 METABRIC patients.
Rows form the four mutually exclusive combinations of the two non-exclusive
carriage indicators and are ordered within each
group by PAM50 and LTME profile. \textbf{b,} Overall survival across the four
joint R/P groups. \textbf{c,} Overall survival by R carriage in the complete
METABRIC cohort. \textbf{d,} Overall survival by R carriage within PAM50 Luminal A
tumors. \textbf{e,} Recurrence-free survival across the four joint R/P groups.
\textbf{f,} Recurrence-free survival by R carriage in the complete cohort.
\textbf{g,} Recurrence-free survival by R carriage within Luminal A.
\textbf{h,} Mean measured HER2 intensity in each CycIF cluster.
\textbf{i,} CycIF recurrence-free survival by R fraction (26 high, 66 low).
Curves in \textbf{b--g,i} show the first 200 months. Log-rank tests use all available follow-up.
\textbf{j,} Adjusted hazard ratios per s.d. of CycIF R fraction with 95\% CIs.
}
\label{fig:ltme-outcomes}
\end{figure*}

Patients carried mixtures of LTME states. R and P carriage divided the cohort into four groups (Fig.~\ref{fig:ltme-outcomes}a). R carriage was most frequent in PAM50 HER2-enriched tumors (56.9\%), consistent with its HER2-rich profile, and P carriage was most frequent in Luminal A tumors (57.7\%), but neither state was confined to one molecular subtype.

Because PAM50 subtype is prognostic \cite{parker2009pam50,wallden2015prosigna} and was predictable from patient representations (Fig.~\ref{fig:downstream-benchmarks}b), we examined whether the association between R and survival persisted after adjustment for subtype. The four joint R/P groups differed in overall and recurrence-free survival (Fig.~\ref{fig:ltme-outcomes}b,e and \hyperref[fig:extended-rp-joint-survival]{Extended Data Fig.~6}). We entered R and P carriage together in Cox models for all 587 patients. R carriers had shorter overall survival (Fig.~\ref{fig:ltme-outcomes}c). This association persisted after adjustment for age, clinical HER2 and ER status, Nottingham Prognostic Index (NPI) and lymph-node status (hazard ratio [HR] 1.41, $p=0.0086$). The estimate was similar after adding PAM50 (HR 1.33, 95\% confidence interval [CI] 1.03--1.71, $p=0.031$) and then the number of sampled LTMEs (HR 1.30, 95\% CI 1.01--1.69, $p=0.045$, Supplementary Table S3).

R carriers also had shorter recurrence-free survival (Fig.~\ref{fig:ltme-outcomes}f). After adjustment for clinical variables and PAM50, R remained associated with recurrence-free survival (HR 1.35, 95\% CI 1.01--1.79, $p=0.042$). After further adjustment for LTME count, the estimate remained in the same direction but the confidence interval included 1 (HR 1.31, 95\% CI 0.98--1.75, $p=0.065$). The unadjusted association between P carriage and recurrence-free survival attenuated after adjustment (Extended Data Fig.~4 and Supplementary Table S5a).

We examined survival by treatment receipt (Extended Data Fig.~2). In the unweighted adjusted models, no state-by-treatment interaction met the false discovery rate threshold of 0.05. After inverse-probability weighting, the R-by-hormone-therapy interaction met this threshold for both overall survival ($q=0.0024$) and recurrence-free survival ($q=0.0017$). Covariate imbalance persisted after weighting (maximum absolute standardized mean difference 0.20 for hormone therapy), limiting interpretation of these exploratory associations (Supplementary Tables S8b,c).

The four R/P groups had lower mean held-out concordance than PAM50 subtype for overall survival (0.586 versus 0.632) and recurrence-free survival (0.596 versus 0.629) in the same patients (Source Data for Extended Data Fig.~6). Adding R to clinical variables and PAM50 did not improve overall-survival discrimination (cross-validated c-index 0.680 without R and 0.676 with R, Supplementary Table S4). For five-year recurrence, the paired bootstrap confidence intervals for the change in out-of-fold AUROC included zero both without PAM50 ($\Delta=0.012$, 95\% CI $-0.004$ to 0.029, $p=0.146$) and with PAM50 ($\Delta=0.007$, 95\% CI $-0.006$ to 0.021, $p=0.275$, Extended Data Fig.~3).

In an exploratory subgroup analysis, R carriage stratified overall survival within PAM50 Luminal A tumors (log-rank $p=0.0025$; Fig.~\ref{fig:ltme-outcomes}d). Luminal A recurrence-free survival showed the same adverse direction but was not significant (Fig.~\ref{fig:ltme-outcomes}g). Among the 204 clinically HER2-negative Luminal A tumors, the joint model adjusted for age, NPI, lymph-node status and sampled LTME count showed that R carriage was significantly associated with shorter overall survival (HR=2.01; $p=0.015$) but not with recurrence-free survival (Supplementary Table S5b).

We applied the frozen encoder to 42-marker CycIF images from an independent breast cancer cohort (93 patients, 131 cores) \cite{eng2025spatial}. We re-clustered LTMEs at $K=7$ and assigned the external R label using HER2 subtype frequencies without reference to outcomes (Fig.~\ref{fig:ltme-outcomes}h and Methods). The 27 patients with the highest R fractions formed the R-high group, matching the METABRIC carrier prevalence to the nearest patient. One lacked recurrence follow-up. Among the remaining 92 patients, the R-high group had shorter recurrence-free survival (log-rank $p=0.015$, Fig.~\ref{fig:ltme-outcomes}i). After adjustment for age, tumor size, stage and clinical subtype, a one-standard-deviation increase in R fraction was associated with shorter recurrence-free survival (HR 1.49, 95\% CI 1.09--2.05, $p=0.014$, $n=84$). The confidence interval for overall survival included 1 (HR 1.25, 95\% CI 0.83--1.88, $p=0.29$, $n=83$, Fig.~\ref{fig:ltme-outcomes}j). In a post hoc analysis of cluster 3, which tied with cluster 0 for the highest proportion of HER2-positive carriers, the adjusted recurrence-free survival estimate was similar (HR per s.d. 1.373, 95\% CI 1.002--1.882, nominal $p=0.049$, Source Data for Fig.~5).

P carriers were enriched for ER-positive, progesterone receptor-positive and PAM50 Luminal A tumors and had fewer grade 3 tumors (Extended Data Fig.~5 and Supplementary Table S6). After clinical adjustment and correction for five gene tests, higher P fraction was associated with more frequent MAP3K1 and less frequent TP53 mutations, consistent with luminal A disease \cite{tcga2012breast}. No adjusted association with binary P carriage passed the same correction.

\section*{Discussion}

Interpreting multiplexed imaging data ultimately requires aligning local molecular patterns with the tissue architecture in which they occur. FractalTME achieves this alignment across scales through fractal learning, applying one generative module recursively to nested regions of each image. Each top-level token is therefore shaped by the finer scales it informs, and a unified representation encodes aligned information from subcellular marker patterns to tissue organization. To our knowledge, FractalTME is the first framework to bring this fractal generative principle to multiplexed tissue imaging. Pretraining requires neither cell segmentation nor labels. Frozen representations support prediction of cell and niche identity, tumor phenotype and patient outcomes, as well as unsupervised discovery of local tissue states. Marker reconstruction uses task-specific adaptation.

Across four cancer types, the advantage of FractalTME was greatest for tasks that relate local signals to their spatial context. Marker reconstruction provided the most direct evidence, as a missing protein channel can be inferred from its relationships with other markers and tissue structures. FractalTME recovered every withheld METABRIC marker more accurately than five other image encoders, including recent foundation models for spatial proteomics, and remained the most accurate on average after transfer to an independent CycIF platform, a capability that could extend the reach of fixed antibody panels. Beyond reconstruction, its frozen representations best resolved breast cancer niches and patient-level phenotypes, including PAM50 subtype, HER2 status and tumor grade, and outperformed other encoders on cell identity prediction in colorectal and lung cancers and on tumor-type and IDH classification in brain tumors.

FractalTME can also reveal tumor states that existing classifications do not define. In breast cancer, unsupervised clustering of its representations identified a local HER2-rich state, R, that was associated with shorter overall survival after adjustment for clinical variables, PAM50 and tissue sampling. The recurrence-free survival estimate was more sensitive to adjustment for sampling depth. The overall-survival association was also evident in an exploratory analysis of clinically HER2-negative Luminal A tumors, a group generally considered to have favorable prognosis \cite{parker2009pam50, wallden2015prosigna}, and an analogous state was associated with recurrence-free survival in an independent CycIF cohort \cite{eng2025spatial}. Although most R carriers were clinically HER2-negative, within Luminal A tumors they contained more HER2-positive epithelial cells than non-carriers, indicating that the representation resolved focal HER2 expression that patient-level testing does not capture \cite{hou2023her2}. The interaction between R and hormone therapy depended on weighting, and residual imbalance limits any inference about treatment benefit. HER2-targeted therapy was unavailable in this cohort \cite{marczyk2022her2}. Whether R identifies patients who could benefit from HER2-directed therapy would require prospective evaluation \cite{modi2022destiny}. A second state, P, captured a luminal phenotype. We found little evidence that P carriage was associated with survival after clinical adjustment.

Several limitations remain. Cohort size and training maturity varied, and the small colorectal cohort showed sample-level batch effects. Representation learning did not require segmentation, but cell-level evaluation relied on available cell coordinates. The observational treatment analyses remain susceptible to residual confounding, and because acquisition-batch information was not available, residual staining variation between IMC cores cannot be fully excluded. The CycIF cohort required independent clustering because of partial panel overlap and replicated the recurrence but not the overall-survival association. Prospective, multi-platform studies are needed to establish clinical utility, and the recursive design could be extended to non-malignant tissues and other spatial omics modalities. Despite these limitations, by learning tissue structure recursively, FractalTME exposes multiscale spatial information that existing molecular assays do not encode.
\section*{Methods}

\subsection*{FractalTME architecture and self-supervised objective}

Each input to FractalTME was a local tumor-microenvironment field
$X\in\mathbb{R}^{H\times W\times C}$, where $H$ and $W$ are the spatial dimensions
and $C$ indexes the measured marker channels. The encoder was trained without cell
boundaries, cell type labels or clinical outcomes. At hierarchy level $\ell$, the
current field was partitioned into $T_\ell$ non-overlapping child patches,
\begin{equation}
\mathcal{P}_{\ell}(X_{\ell})=
\left\{X_{\ell,t}\right\}_{t=1}^{T_{\ell}},
\end{equation}
and a random set of token indices $\mathcal{M}_{\ell}$ was replaced by learned mask
tokens. A masked autoregressive transformer produced a contextual state
$h_{\ell,t}$ for each child patch from the visible children, its spatial position
and the parent-level context. Only masked children were passed to the next module,
which recursively repeated the operation at finer spatial support:
\begin{equation}
\mathcal{X}_{\ell+1}=
\left\{X_{\ell,t}:t\in\mathcal{M}_{\ell}\right\},
\qquad
h_{\ell,t}=G_{\ell}\!\left(
\mathcal{P}_{\ell}(X_{\ell}),\mathcal{M}_{\ell},h_{\ell-1}
\right).
\end{equation}
At the terminal level, each normalized marker intensity was quantized into one of
$B=256$ bins. The pixel head was causal across marker channels and was optimized by
the mean channel-wise cross-entropy over terminal masked locations $\mathcal{I}$:
\begin{equation}
\mathcal{L}_{\mathrm{pixel}}=
-\frac{1}{|\mathcal{I}|C}
\sum_{u\in\mathcal{I}}\sum_{c=1}^{C}
\log p_{\theta}\!\left[
q(X_{u,c})\mid h_u,q(X_{u,1:c-1})
\right],
\end{equation}
where $q(\cdot)$ denotes intensity quantization. Intermediate modules additionally
predicted the mean marker vector of the child field as a guiding signal. The total
self-supervised objective was
\begin{equation}
\mathcal{L}_{\mathrm{FractalTME}}=
\mathcal{L}_{\mathrm{pixel}}+
\sum_{\ell=2}^{L-1}\mathcal{L}^{(\ell)}_{\mathrm{guide}}.
\end{equation}
The top MAR module produced a 1,024-dimensional token at each position of a $16\times16$ spatial grid. Unless otherwise stated, these top-grid tokens formed the frozen representation used downstream: they were mapped to annotated cells, averaged within an LTME or aggregated within a patient according to the evaluation task. Hidden states from the deeper recursive modules were not concatenated into the standard downstream embedding; those modules contributed through the self-supervised objective. The task-adapted marker-reconstruction experiment below was the explicit exception and fused features from all three MAR levels of the in256 model (256-pixel network input; see below). Exact hierarchy sizes, transformer widths, selected checkpoints and cohort-specific training parameters are reported in Supplementary Table~S1.

\subsection*{Cohorts, preprocessing and tiling}

We analyzed breast-cancer and brain-tumor imaging mass cytometry (IMC), non-small cell lung-cancer IMC and colorectal-cancer CODEX data \cite{curtis2012metabric,danenberg2022metabric,karimi2023brain,sorin2023lung,schurch2020crc}. Cohort sizes, imaging platforms, marker panels, available cell annotations and the numbers of fields and cells entering analysis are reported in Supplementary Table~S1. Marker channels were aligned by name within each cohort and stored in a common channel order. Fields smaller than the required window were zero-padded at the lower and right boundaries. Where conversion from the source format was required, each channel was linearly mapped to 8-bit intensity while preserving its spatial arrangement.

Tissue masks supplied by the preprocessing pipeline were used to sample $128\times128$-pixel fields; no cell segmentation was used to define these fields or to train FractalTME. Intensities $I\in[0,255]$ were transformed according to the implemented capped normalization,
\begin{equation}
z=\frac{I/255-0.5}{0.3},
\qquad
\widetilde{I}=\frac{1}{5}\,
\operatorname{clip}\!\left(\min(z,50),-5,5\right).
\end{equation}

For the METABRIC acquisition grid, one pixel corresponds to approximately 1~$\mu$m, so each sampled field spans $128\times128~\mu$m. The source-cohort count in Fig.~1c includes all 718 source-imaged METABRIC identifiers, whereas downstream benchmark analyses used the 716 image-covered identifiers with complete matched observations. The discovery analysis was restricted further to the 587-patient imaging--PAM50 intersection so that every LTME state could be interpreted against matched receptor, PAM50 and clinical annotations.

During self-supervised training, fields were bilinearly resized to the network input size, independently reflected horizontally and vertically with probability 0.5, and rotated by an angle sampled uniformly between $-90^\circ$ and $90^\circ$. The in64 model used a $64\times64$-pixel network input, whereas the in256 model used a $256\times256$-pixel network input. METABRIC was encoded with both models: in64 was used for native cell-scale marker and spatial niche analyses, and in256 provided the broader context used for LTME discovery and the main patient-level benchmarks. The exploratory patient-level ablation used in64 embeddings (Supplementary Table S9). Brain used in256; Lung and CRC used in64 for the reported analyses. The TME-niche result in Fig.~\ref{fig:downstream-benchmarks}b used tile-grouped held-out evaluation.

\subsection*{Ground-truth cell-level annotations}

All four cohorts included annotations released by the original studies \cite{danenberg2022metabric,karimi2023brain,sorin2023lung,schurch2020crc}. METABRIC, Brain IMC and CRC CODEX provided segmented cells with marker-derived phenotype or spatial niche labels. METABRIC contained 32 released cell-phenotype classes. Lung IMC provided cell-boundary indices and 17 cell type labels; boundary centroids were mapped to the same 128-pixel fields used by every encoder, and the dominant labeled cell type in each field was used for the matched tile-level benchmark. These annotations were used only for evaluation and were not required to train FractalTME.

\subsection*{Downstream evaluation}

All downstream tasks used frozen embeddings except the explicitly task-adapted masked-marker reconstruction experiment. Patient-level phenotype classification used five-fold stratified cross-validation after aggregating tile or cell representations within each patient. For the FractalTME--VirTues ER head-to-head analysis, both methods used their final encoder layer in five outer patient folds; within each outer training set, three inner patient folds jointly selected one shared classifier and hyperparameter setting, and classification thresholds were calibrated using training data only. 

The FractalTME CDH1 readout retained the native $16\times16$ token layout so that spatial organization was not lost during global pooling. For every tile it computed label-independent local spatial variation, horizontal and vertical gradients, Laplacian magnitude, quadrant heterogeneity and anisotropy, and summarized each descriptor across a patient's tiles by its mean, s.d., 90th percentile and maximum. In five outer patient folds, three inner patient folds selected the training-fold ANOVA feature count and classifier. This spatial readout was motivated by the known tissue architecture of CDH1-deficient lobular disease and was not used for the other mutation tasks. 

Five-year RFS and mortality labels included events by 60 months and controls observed event-free through 60 months; patients censored earlier without an event were excluded. For the cluster added-value analysis, the clinical covariates comprised age, clinical HER2 and ER status, Nottingham Prognostic Index (NPI) \cite{haybittle1982npi} and lymph-node status; PAM50 was added as a separate categorical predictor. Clinical-only models were compared with models additionally containing R, R and P, or the full seven-cluster composition (represented by six of the seven fractions) in identical five-fold splits of 531 complete cases. Numeric features were standardized within each training fold and balanced logistic regression was fitted without updating the image encoder or cluster assignments. AUROC differences were assessed by 5,000 paired patient-level bootstrap replicates; nested logistic-regression likelihood-ratio tests were fitted on the same complete-case cohort. Mutation status was derived from METABRIC targeted sequencing of 173 genes and defined as at least one non-silent somatic mutation versus sequenced wild type. Spatial-niche classification used a fixed 80:20 split derived from stratified five-fold group assignment, with the 128-pixel tissue tile as the group so that no tile contributed cells to both training and test sets. Cross-cohort cell-type evaluation used the exact same observations and folds for all six encoders within each cohort.

METABRIC used 778,992 exactly matched cells from 716 image-covered patient identifiers and all 32 phenotypes; METABRIC and Brain used native FractalTME and ViT-MAE cell representations, whereas CANVAS, ResNet-50, KRONOS and VirTues representations were assigned to each cell from its containing field. In CRC and Lung, each observation was a matched 128-pixel field labeled by the dominant biological cell type among at least three annotated cells; non-cell CRC labels were excluded. Cells spanning field boundaries were counted once, using the FractalTME local view covering the largest number of cell-occupied tokens. CRC/Lung classes required at least 20 shared fields and Brain classes at least 50 shared cells; every class also had to occur in at least five independent patient or sample groups. Within each cohort, identical five-fold stratified grouped splits kept all observations from one patient or sample in one fold. Each frozen embedding was evaluated using training-fold standardization and a fixed class-weighted ridge linear classifier ($\alpha=1$; LSQR solver); balanced accuracy was the primary metric. Matched tile-only Brain and METABRIC analyses were retained as sensitivity analyses. CRC transfer classifiers were trained on one tissue-microarray core and evaluated on the paired core from the same patients.

For the additional cohort-specific endpoints, the six encoder representations were restricted to exact shared 128-pixel fields and averaged within patient or sample (10,815 fields from 716 METABRIC image identifiers, 15,209 fields from 185 Brain patients, 11,698 fields from 35 CRC patients and 14,988 fields from 414 Lung samples). METABRIC classification endpoints comprised ILC-versus-IDC histology, cellularity and stage; its time-to-event endpoints comprised overall and recurrence-free survival. Classification used identical five-fold stratified patient splits, training-fold standardization and the same fixed class-weighted ridge classifier ($\alpha=1$), with no encoder-specific head selection. Classes represented by fewer than five patients were excluded; CRC MSI was consequently not evaluated. Survival probes used the same patient folds, fold-internal standardization, principal-component reduction to at most eight components and a fixed ridge-penalized Cox model ($\alpha=1$). Held-out Harrell concordance index \cite{harrell1996models} was primary, and Uno IPCW concordance \cite{uno2011cstat} truncated at the training-fold 80th event-time percentile was secondary. Brain overall survival used the released survival time and event indicator; the GBM-only endpoint was not estimable because all 80 evaluable cases had an observed event. CRC overall and disease-free survival and Lung overall survival used their released time-to-event and censoring variables. Exploratory uncertainty was assessed by 10,000 paired patient bootstrap replicates, stratified by true class for classification. No encoder was updated, and neither endpoint-specific hyperparameters nor a favorable metric were selected per method.

\subsection*{Task-adapted target-absent marker reconstruction}

For task-adapted target-absent reconstruction, METABRIC patients were partitioned into 430 training, 143 development and 143 locked-test patients (patient-split seed 20260812). Model adaptation used 6,208 training tiles, and architecture and checkpoint selection used only the development split. The selected FractalTME checkpoint and evaluation rule were frozen before a single evaluation on 2,101 tiles from the locked-test patients. For every method, the complete target channel was omitted from its native representation or set to zero before encoding, accompanied where supported by an explicit binary missingness mask, and supplied the target for task-specific training and evaluation. The representative analysis used CD8, CXCL12, HER2 (D8F12), Ki-67 and panCK; the complete analysis evaluated the same 37 protein markers for all six encoders. Predictions and targets were mapped to a common $64\times64$ grid, and losses and reported metrics were restricted to pixels in the withheld target channel.

The FractalTME in256 checkpoint used for Fig.~2 was pretrained without labels on the METABRIC imaging cohort, including images from all 143 locked-test patients. The patient split therefore applies to task-specific reconstruction training and model selection. For each masked input, the target channel was set to zero and a binary channel-mask map was projected into the token embedding so that a missing channel remained distinct from a genuinely measured zero. The corrupted field was passed through all three in256 MAR modules (feature widths 1,024, 512 and 256); their nested feature maps were aligned to the image grid, projected to 64 dimensions per level and fused. A three-layer, 256-dimensional transformer decoder with eight attention heads was combined with a 128-dimensional, four-layer factorized decoder that alternated spatial and marker attention. Marker-specific output heads were supplemented by direct cross-marker, convolutional, U-Net and matched-context residual paths and a per-marker affine output calibration. These branches received only the corrupted image and its binary mask. The categorical terminal pixel head used for self-supervised pretraining was not reused: reconstruction adaptation predicted continuous intensities on the common $64\times64$ grid.

The shared task-specific reconstruction training used whole-channel masking, with up to 25\% of the otherwise visible channels randomly dropped to improve panel robustness. Dropped visible channels were excluded from the loss. On masked pixels, the training objective was
\begin{equation}
\mathcal{L}_{\mathrm{recon}}=
\operatorname{MSE}_{\mathcal{M}}+0.08\,(1-r_{\mathcal{M}}),
\end{equation}
where $r_{\mathcal{M}}$ is the mean channel-wise Pearson correlation over masked pixels. The pretrained encoder and reconstruction components were jointly trained with AdamW during task-specific reconstruction training; development-selected fine-tuning stages then targeted the marker subsets that remained weakest within the same shared model, while leaving the encoder and reconstruction pathway trainable. The resulting weights were consolidated in one shared checkpoint with 37 output heads. Its freeze rule required all 37 development-marker $R^2$ values to exceed the fixed VirTues development reference by at least 0.01. The checkpoint path, SHA-256 digest and rule were recorded before the locked test was opened, and no locked-test result was used to revise the model.

CANVAS and ViT-MAE were initialized from their cohort-specific METABRIC checkpoints and their encoders and native MAE decoders were adapted for ten epochs on the same training patients. For CANVAS, 128-pixel fields were resized to $224\times224$ pixels, yielding a $14\times14$ grid of 1,024-dimensional tokens; ViT-MAE resized each field to $64\times64$ pixels and yielded an $8\times8$ grid of 256-dimensional tokens. The published KRONOS ViT-S/16 checkpoint was frozen, the target image channel and its marker token were omitted, and a marker-conditioned pixel head was fitted for ten epochs to its $8\times8$ grid of 384-dimensional features. The ImageNet-1K ResNet-50 was adapted to 39-channel input by repeating the mean RGB first-layer weights, frozen, and coupled to an analogous marker-conditioned head fitted for ten epochs to its $7\times7$, 2,048-dimensional layer-4 feature map; its 128-pixel fields were resized to $224\times224$ pixels. The official VirTues \texttt{virtues-sp32} encoder-decoder was evaluated without METABRIC split-specific fine-tuning, using $4\times4$ marker-token grids from 128-pixel fields. This released VirTues checkpoint was pretrained on a multi-cohort corpus that included the Danenberg \textit{et al.} METABRIC imaging cohort; we therefore do not interpret it as a METABRIC-withheld model. Supplementary Table S2 reports the locked-test scores and a method-by-method fairness audit of checkpoint provenance, trainable components, native dimensions, target masking and CycIF deployment. The comparison uses a common patient split, absent target channel and scoring grid, but is not matched for pretraining-corpus size or trainable-parameter count.

METABRIC performance was the coefficient of determination, $R^2=1-\sum_i(y_i-\hat y_i)^2/\sum_i(y_i-\bar y)^2$, over withheld-channel pixels. For cross-platform CycIF transfer, we reported masked-pixel Pearson correlation to separate spatial agreement from platform-specific intensity calibration. We retained 15 exact protein-marker matches and excluded HER2, CD45 and the pan-cytokeratin composite because their mappings were ambiguous. The first five complete CycIF scenes (five patients; 389 tiles) formed an external-development partition used to select the final FractalTME training configuration. The configuration was then frozen and evaluated once on the next 44 complete scenes, comprising 44 different patients and 3,342 tiles; the two partitions shared no patients.

The CycIF experiment used a separate 15-marker FractalTME reconstruction checkpoint, not the METABRIC-only 37-marker checkpoint evaluated above. It was initialized from the same cohort-pretrained in256 backbone and trained using METABRIC together with at most 3,000 auxiliary training tiles from each of CRC, Brain and Lung. Training mixed whole-marker, niche and independent masks in proportions 0.34, 0.33 and 0.33, respectively, used a maximum visible-channel dropout of 20\%, and added correlation and spatial-gradient terms with weights 0.12 and 0.01 to the masked-pixel MSE. It retained the hierarchical and factorized decoder described above and additionally used a visible-pixel interpolation residual. CycIF development targets were used only to choose among completed configurations; no CycIF image supplied a training gradient. CANVAS, ViT-MAE, KRONOS and ResNet-50 instead used their METABRIC-trained reconstruction components, and VirTues used its official released encoder--decoder. Every method received the same available CycIF channels, the target marker was removed before encoding, and predictions were scored on the same $64\times64$ grid. No target value from the 44-patient test partition was used for fitting, model selection or calibration. Per-marker correlations pooled all masked pixels in that partition; the reported panel summary is the unweighted mean across 15 markers.

\subsection*{Unsupervised LTME clustering and receptor-based state naming}

For the breast cancer LTME analysis, we used frozen cell representations from all patients in the 587-patient METABRIC cohort with available imaging data and PAM50 subtype. Cells were grouped by patient identifier, tissue-core directory and within-core tile index before their representations were averaged, preventing identically numbered tiles from different cores from being merged. This yielded 9,240 LTMEs. Cluster resolution was assessed over $K=2$--20 without attention filtering, clinical or molecular annotations, survival time, event status, Cox statistics or hazard ratios. For each $K$, K-means used ten initializations and seed 42. We recorded within-cluster sum of squares, silhouette coefficient on a fixed sample of 4,000 LTMEs and initialization stability as the mean pairwise adjusted Rand index across five single-start fits. The elbow was defined as the maximum distance of the normalized decreasing inertia curve below the chord joining its endpoints and selected $K=7$. At this resolution, cluster sizes ranged from 859 to 1,978 LTMEs.

For each cluster, a patient was considered a carrier when the cluster fraction exceeded its cohort median; for R and P the medians were zero, making carriage equivalent to the presence of at least one assigned LTME. Carriage was therefore non-exclusive. State labels were assigned from receptor annotations after clustering and without survival data. R was the state with the highest frequency of HER2 copy-number gain or amplification among carriers. After excluding R, P was the state with the highest ER immunohistochemistry-positive carrier fraction. For these naming rules, we counted \texttt{GAIN} or \texttt{AMPLIFIED} in \texttt{HER2\_SNP6} and entries containing \texttt{POS} in \texttt{ER\_IHC} after conversion to uppercase. All carriers contributed to the denominators, including those with missing or indeterminate annotations.

For clinical associations, mutation models, survival analyses, treatment weighting and prognostic discrimination, we linked \texttt{HER2\_STATUS} and \texttt{ER\_STATUS} from the METABRIC sample table by patient identifier. We coded positive as 1 and negative as 0 and treated other or missing entries as missing in analyses requiring that variable. Both statuses were available for all 587 patients (73 HER2-positive and 461 ER-positive). We display R and P together and label the remaining states S1--S5. Source Data for Fig.~4 map these labels to the original cluster identifiers.

For cluster characterization, LTME embeddings were reduced to 50 principal components and visualized by UMAP \cite{mcinnes2018umap} (cosine distance; 30 neighbors; minimum distance 0.15; seed 42). For each of the 37 non-DNA protein channels, we averaged cell-level intensity within every patient--state combination and then averaged those values across contributing patients, giving each patient equal weight. Values displayed in the heatmap were standardized across the seven states separately for each protein. As an explanatory sensitivity analysis, each state was compared with all other states represented in the same patient using a two-sided paired Wilcoxon test, with Benjamini--Hochberg correction \cite{benjamini1995fdr} across the 37 proteins within each state. We also recorded the number of contributing patients and the largest and top-five patient fractions for each state. The patient-by-state LTME-fraction matrix was first partitioned into the fixed order $R^{-}/P^{-}$, $R^{+}/P^{-}$, $R^{-}/P^{+}$ and $R^{+}/P^{+}$ and then ordered by PAM50 and Ward hierarchical clustering within each block. Patient-level PAM50, clinical HER2 and clinical ER annotations were aligned to the same rows; positive, negative and missing receptor status were displayed separately. Cell-phenotype and spatial niche compositions were calculated from cells assigned to LTMEs in each state and expressed as log$_2$ enrichment relative to the cohort-wide composition; niche analyses used cells with an available niche annotation. Clinical HER2 and ER overlays were calculated from the patient-level receptor annotation of the tumor contributing each LTME, whereas local receptor-rich phenotypes were calculated directly from cells inside each LTME. Within PAM50 Luminal A tumors, carrier and non-carrier cell and niche proportions were compared at the patient level using two-sided Mann--Whitney tests with Benjamini--Hochberg correction within each feature class. To assess core-level staining, we computed the mean pixel intensity of each HER2 channel (3B5 and D8F12) within the tissue mask of each of the 655 tissue-core images from the 587 patients, excluding background pixels. Cores containing at least one R-assigned LTME (175 cores) were compared with R-free cores (480 cores) using two-sided Mann--Whitney tests. Within the 15 patients contributing both core types, per-patient mean differences were tested using exact two-sided Wilcoxon signed-rank tests.

For P characterization, two-sided Fisher exact tests compared binary receptor, PAM50 Luminal A, grade, NPI and treatment attributes between carriers and non-carriers; odds-ratio confidence intervals used the log-odds standard error, with a 0.5 correction only for zero cells. Treatment receipt was analyzed descriptively and not as response. Continuous NPI, grade and nonsynonymous mutation burden were compared using two-sided Mann--Whitney tests, and the complete PAM50 distribution using a chi-squared test with Cramer's $V$. Mutation status denoted at least one non-silent somatic alteration among sequenced patients. Five prespecified breast-cancer genes (PIK3CA, TP53, GATA3, MAP3K1 and CDH1) were evaluated using Fisher exact tests and binomial generalized linear models containing either P carriage or standardized P fraction together with age, ER, HER2, NPI, grade and PAM50. Benjamini--Hochberg correction was applied within the nine-attribute clinical--treatment family, the three continuous attributes and the five-gene mutation family, separately for each adjusted exposure.

Overall survival and recurrence-free survival associations were assessed only after signature discovery. The METABRIC recurrence-free survival endpoint comprised loco-regional relapse, distant relapse or breast-cancer-specific death. We compared carrier and non-carrier groups using Kaplan--Meier estimates \cite{kaplan1958nonparametric} and log-rank tests, and used Cox proportional-hazards models \cite{cox1972regression} with a ridge penalizer of 0.01 for adjusted analyses. R and P were entered simultaneously in the prespecified primary additive Cox models, without an interaction term. Because the cohort median fraction was zero for both states, R$^{-}$ and P$^{-}$ denote patients with no LTME assigned to that state and form the respective reference groups; each binary HR therefore compares carriers with non-carriers conditional on the other state and the stated covariates. The prespecified clinical covariates were age at diagnosis, clinical HER2 and ER status, PAM50, Nottingham Prognostic Index and lymph-node status. To assess sensitivity to tissue sampling depth, we additionally fitted models containing the log$_2$ number of sampled LTMEs per patient and models containing both standardized continuous cluster fractions (number of LTMEs in each cluster divided by the patient's total number of LTMEs). Recurrence analyses also tested carriage defined by at least two assigned LTMEs, at least 5\% of a patient's LTMEs and the upper-quartile fraction. A targeted sensitivity analysis restricted PAM50 Luminal A tumors to patients annotated as clinically HER2-negative and repeated the R log-rank and joint R/P Cox analyses for both endpoints. Because clinical HER2 was fixed by restriction and clinical ER and PAM50 were invariant in this subset, adjusted models contained age, NPI and lymph-node status, with sampled log$_2$ LTME count added in the final specification. An R-by-P product term was evaluated only as a non-primary sensitivity analysis.

For overall-survival discrimination (Supplementary Table S4), we fitted Cox models with a ridge penalty of 0.1 in five event-stratified folds and assessed held-out inverse-probability-of-censoring-weighted concordance and time-dependent AUC at five and ten years. For the direct R/P-versus-PAM50 grouping comparison, the four joint carriage categories and six displayed PAM50 categories were each fitted as categorical Cox predictors with a ridge penalty of 0.05 on the same 587 patients. We averaged held-out Harrell concordance across ten repeats of five event-stratified folds (seeds 42--51), using the same splits for both groupings.

For each recorded treatment and endpoint, the interaction model jointly included R, P, treatment, R-by-treatment, P-by-treatment and the same clinical variables and PAM50. Stabilized inverse-probability weights were estimated separately for each treatment by logistic regression on age, HER2, ER, NPI, lymph-node status and PAM50 with propensity scores clipped to 0.02--0.98. We truncated stabilized weights at the empirical first and 99th percentiles and used robust standard errors for weighted Cox models \cite{austin2015iptw}. Benjamini--Hochberg correction was applied across the 12 R/P interaction tests separately for the adjusted and adjusted-plus-IPW families. Schoenfeld-residual tests \cite{schoenfeld1982residuals} with a rank-time transform assessed proportional hazards for the primary overall- and recurrence-free survival specifications. For the IPW analyses, we report treatment-arm propensity overlap, truncated-weight effective sample sizes and standardized mean differences before and after weighting (Supplementary Table S8 and Source Data).

\subsection*{Independent CycIF replication}

Registered CycIF images and released single-cell coordinates and clinical annotations were obtained from the independent breast-cancer cohort of Eng \textit{et al.}\ \cite{eng2025spatial}. Of the 102 reported CycIF patients, 93 patients (131 cores; 479,860 cells) had both evaluable images and overall survival or recurrence follow-up. Twenty available source channels were mapped, using marker identity only, into 23 of the 39 METABRIC model channels. HER2 and DAPI were copied to their corresponding duplicate antibody or nuclear slots, CD45 was used as the parent-marker proxy for CD45RA and CD45RO, pan-cytokeratin was the maximum of CK7, CK8 and CK19, and unmatched channels were zero-filled. These rules were fixed without external outcome data. Each source channel was min--max scaled within a core, matching METABRIC preprocessing. CycIF pixels (0.325~$\mu$m per pixel) were resampled to the METABRIC physical grid (1~$\mu$m per pixel); 128-$\mu$m tiles were then resized to $256\times256$ pixels and encoded with the frozen METABRIC in256 checkpoint. Released cell centroids were used only to map local $16\times16$ encoder tokens to cells, after which cell tokens were averaged within each 128-$\mu$m LTME.

No METABRIC patient representation or outcome was used to fit the external clustering. We fitted K-means with the unsupervised METABRIC resolution $K=7$ (ten initializations; seed 42) to all 10,080 external LTME embeddings. We identified carriers of each external cluster by a fraction above its cohort median. We used the recorded HER2$^+$ and ER$^+$ subtype categories as proxies for the METABRIC naming variables. Clusters 0 and 3 tied for the highest proportion of HER2$^+$ carriers (7/46 each). The selection code returned the first maximum in ascending cluster order, assigning cluster 0 to R before the survival data were joined. Cluster 4 had the highest ER$^+$ proportion after excluding R and was assigned to P. Measured HER2 intensity provided a separate check (Fig.~\ref{fig:ltme-outcomes}h). We also evaluated cluster 3 in a post hoc sensitivity analysis (Source Data for Fig.~5).

For the primary CycIF survival models, we standardized continuous cluster fractions within the external cohort and adjusted for age, tumor size, clinical stage and subtype using complete cases for each endpoint. For visualization, we ranked patients by decreasing fraction and broke ties by ascending patient identifier. We rounded the METABRIC prevalences multiplied by 93 to the nearest integer before restricting to patients with follow-up (R, $93\times168/587$ giving 27 patients, and P, $93\times254/587$ giving 40). Clustering, label assignment and ranking used no survival outcomes.

\subsection*{Baseline methods}
\begin{itemize}
    \item \textbf{CANVAS} \cite{tan2025canvas}: ViT-Large masked autoencoder (1,024-dimensional embeddings) trained without segmentation on multiplexed tissue images. We trained cohort-specific CANVAS encoders using the original recipe (cap normalization at 50, 75\% mask ratio, 128-pixel tiles resized to 224$\times$224 pixels); METABRIC was trained for 250 epochs and CRC and Brain for 40 epochs, by which point their losses had plateaued. CANVAS produces tile-level embeddings, which were used directly in the matched downstream evaluations.

  \item \textbf{ViT-MAE} \cite{he2022mae}: vision transformer with masked-autoencoder pretraining (100 epochs per dataset), producing 256-dimensional embeddings. This single-scale comparator differs from FractalTME in encoder width and training duration as well as in spatial hierarchy.

  \item \textbf{VirTues} \cite{wenckstern2025virtues}: We used the published \texttt{virtues-sp32} checkpoint without fine-tuning. Each cohort was processed as 128$\times$128-pixel tiles using the authors' tissue-level preprocessing (99th-percentile clipping, $\log(1+x)$ transformation, Gaussian smoothing and channel-wise standardization). Protein identities were represented by mean-pooled ESM-2 priors \cite{lin2023esm}; non-protein nuclear dyes were excluded. We mean-pooled the returned spatial patch summaries to obtain one 512-dimensional embedding per tile.

  \item \textbf{KRONOS} \cite{shaban2025kronos}: We used the released \texttt{MahmoodLab/kronos} checkpoint without fine-tuning and extracted its 384-dimensional patch representation from the same 128$\times$128-pixel tiles. Channels present in the authors' marker catalog used the released marker identifiers and normalization statistics; previously unseen panel markers were assigned distinct identifiers and standardized using cohort-specific training-image statistics.

  \item \textbf{ResNet-50} \cite{he2016resnet}: ImageNet-pretrained with its input layer adapted for multichannel input by averaging weights across channels. We extracted 2,048-dimensional features from the penultimate layer as a generic transfer-learning baseline.

  \item \textbf{Raw markers}: Mean biomarker expression per cell or tile. Represents the conventional molecular-profiling approach.

  \item \textbf{PCA(markers)}: Principal component reduction of marker features. Tests whether dimensionality reduction alone can capture spatial information.

\end{itemize}

\subsection*{Data availability}

This study re-analyzed previously published, de-identified spatial-proteomics and clinical data. The source data and access routes are documented in the cited source studies: METABRIC imaging and clinical data, Danenberg \textit{et al.} (\url{https://doi.org/10.1038/s41588-022-01041-y}); Brain IMC, Karimi \textit{et al.} (\url{https://doi.org/10.1038/s41586-022-05680-3}); Lung IMC, Sorin \textit{et al.} (\url{https://doi.org/10.1038/s41586-022-05672-3}); CRC CODEX, Sch{\"u}rch \textit{et al.} (\url{https://doi.org/10.1016/j.cell.2020.07.005}); and CycIF breast-cancer imaging, Eng \textit{et al.} (\url{https://doi.org/10.1172/jci.insight.176749}). These third-party datasets remain subject to the access terms and licenses of their original providers. Cohort counts and UMAP coordinates for Fig.~1c,d and numerical data for Figs.~2--5, Extended Data Figs.~1--8 and Supplementary Tables S3--S5, S6a,b, S8 and S9 are provided with this paper as Source Data. Processed tiles, embeddings and trained FractalTME checkpoints will be deposited at \href{https://github.com/SongW-SW/FractalTME}{https://github.com/SongW-SW/FractalTME}, subject to the original cohort data-use terms.

\subsection*{Code availability}

Code used for preprocessing, FractalTME training, baseline evaluation, statistical analysis and figure generation will be available at \href{https://github.com/SongW-SW/FractalTME}{https://github.com/SongW-SW/FractalTME}. The code will be distributed under the MIT license. %

\section*{Funding}
This work was supported in part by NIH grants R01EB036016, R01EB037101, and R01MH143267. The content is solely the responsibility of the authors and does not necessarily represent the official views of the NIH.

\section*{Author contributions}

S.W. and K.T. contributed equally to the work. S.W. implemented the method and conducted the computational analyses. K.T. interpreted the results. S.W. and K.T. curated the data, designed the model evaluation and downstream tasks, and prepared the manuscript and figures. M.Q. contributed to figure preparation, visualization and manuscript review. Q.L. and T.C. served as joint senior authors and contributed to manuscript review and editing.

\section*{Competing interests}
The authors declare no competing interests.

\section*{Ethics approval and consent}

This study used only previously published, publicly accessible, de-identified datasets. No new participant recruitment, human-subject intervention or identifiable data collection was performed for this secondary analysis; therefore, no additional institutional review board approval or consent was required. Participant recruitment, consent and primary-study ethics oversight are described in the corresponding source publications.

\clearpage
\bibliography{sn-bibliography}%

\clearpage
\section*{Supplementary Information}
\makeatletter
\renewcommand{\fnum@figure}{}
\renewcommand{\fnum@table}{}
\makeatother
\input{supplementary_figures_current}

\clearpage
\section*{Supplementary Tables}
\input{supplementary_tables_current}
\end{document}

%% file: supplementary_figures_current.tex
\section*{Extended Data Figures}

\begin{figure}[p]
\centering
\includegraphics[width=0.92\linewidth]{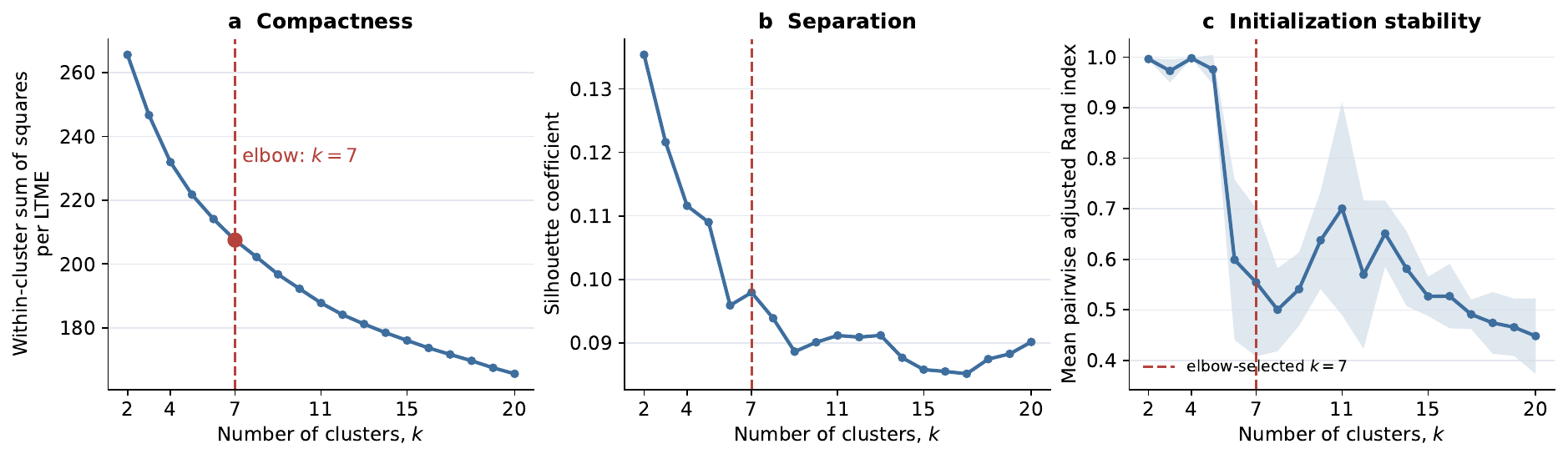}
\caption{\textbf{Extended Data Figure 1 | Unsupervised selection of the LTME cluster resolution.} Within-cluster sum of squares per LTME, silhouette coefficient and initialization stability across $K=2$--20. The maximum-distance elbow selected $K=7$.}
\label{fig:ed-cluster-selection}
\end{figure}

\begin{figure}[p]
\centering
\includegraphics[width=0.98\linewidth]{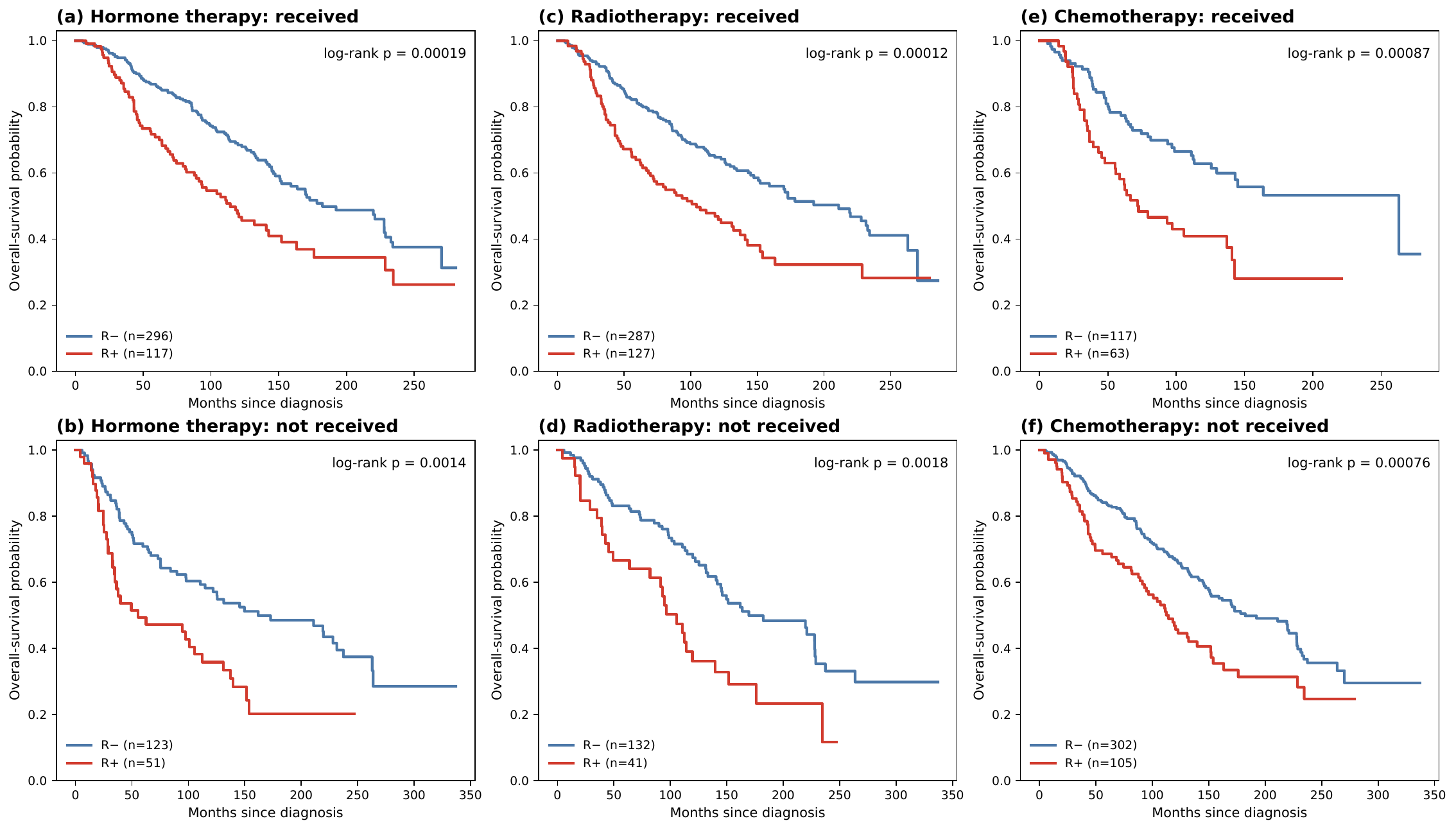}
\caption{\textbf{Extended Data Figure 2 | Overall-survival stratification by R across observed treatment contexts.} Kaplan--Meier curves compare R carriers and non-carriers among patients who did or did not receive hormone therapy, radiotherapy or chemotherapy (unadjusted log-rank p-values reported).}
\label{fig:ed-treatment-km}
\end{figure}

\begin{figure}[p]
\centering
\includegraphics[width=0.82\linewidth]{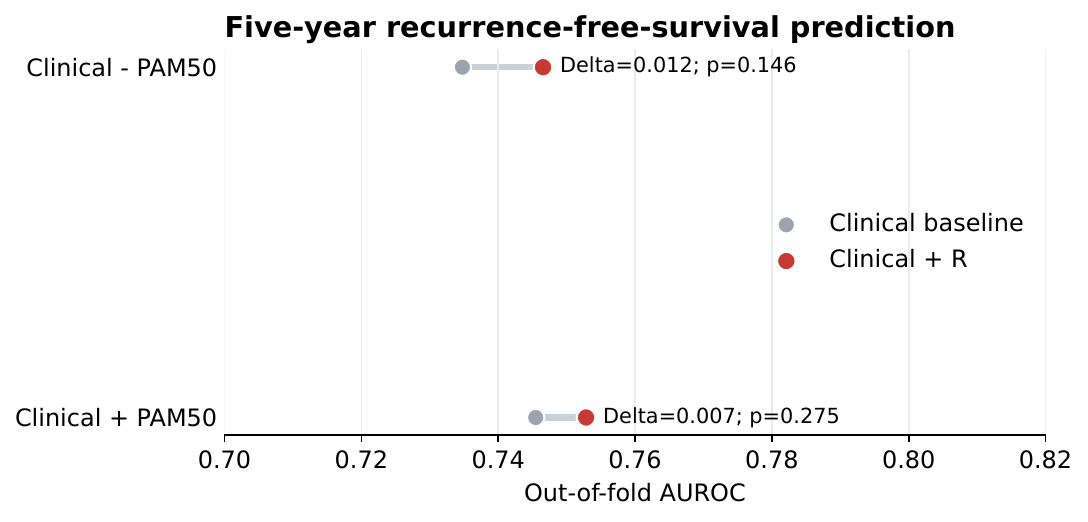}
\caption{\textbf{Extended Data Figure 3 | Added value of R for five-year recurrence-free-survival prediction.} Out-of-fold AUROC from clinical models before and after R carriage was added, with and without PAM50. Horizontal connectors show paired models evaluated on the same patients; reported p-values use 5,000 paired patient-level bootstrap replicates.}
\label{fig:ed-rfs-added-value}
\end{figure}

\begin{figure}[p]
\centering
\includegraphics[width=0.98\linewidth]{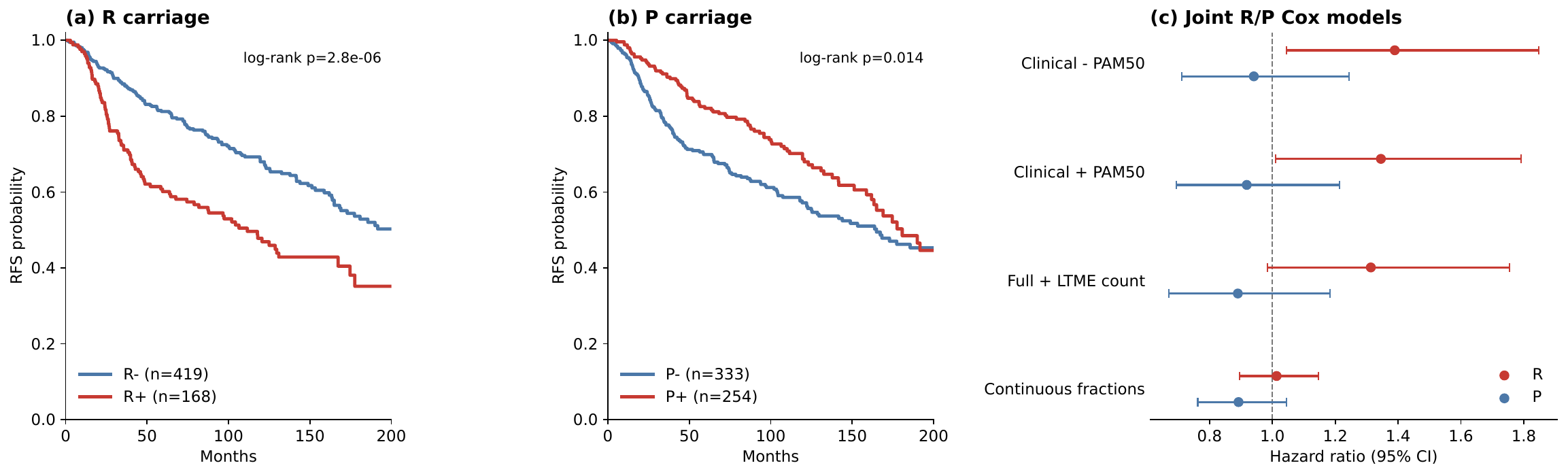}
\caption{\textbf{Extended Data Figure 4 | Complete METABRIC recurrence-free-survival analysis of the R and P states.} \textbf{(a,b)} Kaplan--Meier estimates for binary R and P carriage in the 587-patient imaging--PAM50 cohort (unadjusted log-rank p-values reported). \textbf{(c)} Hazard ratios and 95\% confidence intervals from additive Cox models containing R and P simultaneously. Clinical covariates comprise age, clinical HER2 and ER status, Nottingham Prognostic Index and lymph-node status; full clinical models add PAM50 and, where indicated, the log$_2$ number of sampled LTMEs. Continuous-fraction hazard ratios are per s.d. Full numerical results and alternative carriage definitions are given in Supplementary Table S5a.}
\label{fig:ed-metabric-rfs}
\end{figure}

\begin{figure}[p!]
\centering
\includegraphics[width=0.90\linewidth]{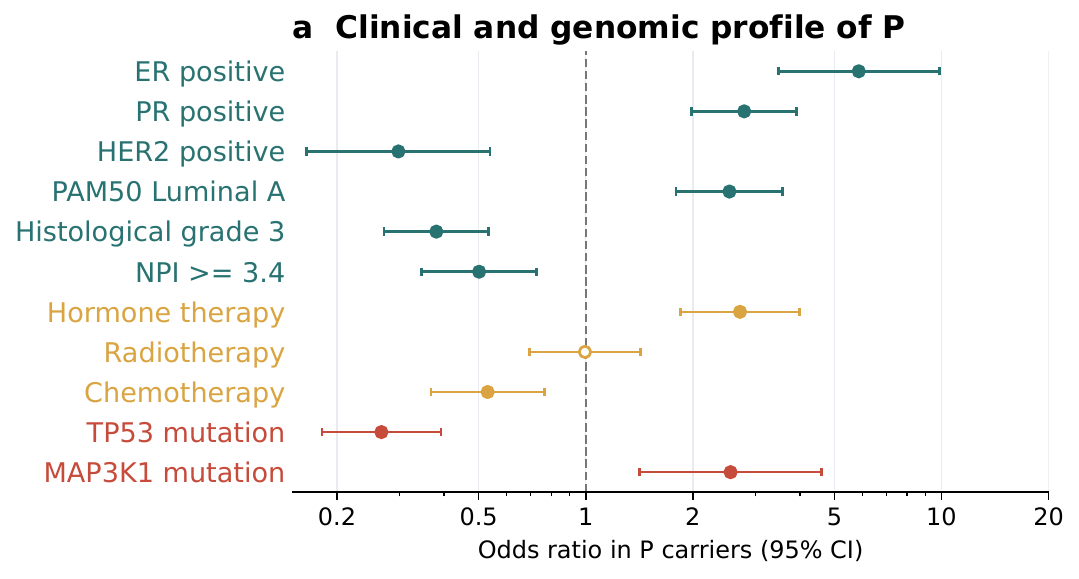}
\caption{\textbf{Extended Data Figure 5 | Clinical and genomic characterization of the P spatial state.} Unadjusted odds ratios and 95\% confidence intervals compare METABRIC P carriers with non-carriers. HER2 and ER refer to clinical status. Filled points pass Benjamini--Hochberg $q<0.05$ within the clinical--treatment or mutation family. Complete prevalence estimates and adjusted models are reported in Supplementary Table S6.}
\label{fig:extended-p-characterization}
\end{figure}

\begin{figure}[p!]
\centering
\includegraphics[width=0.82\linewidth]{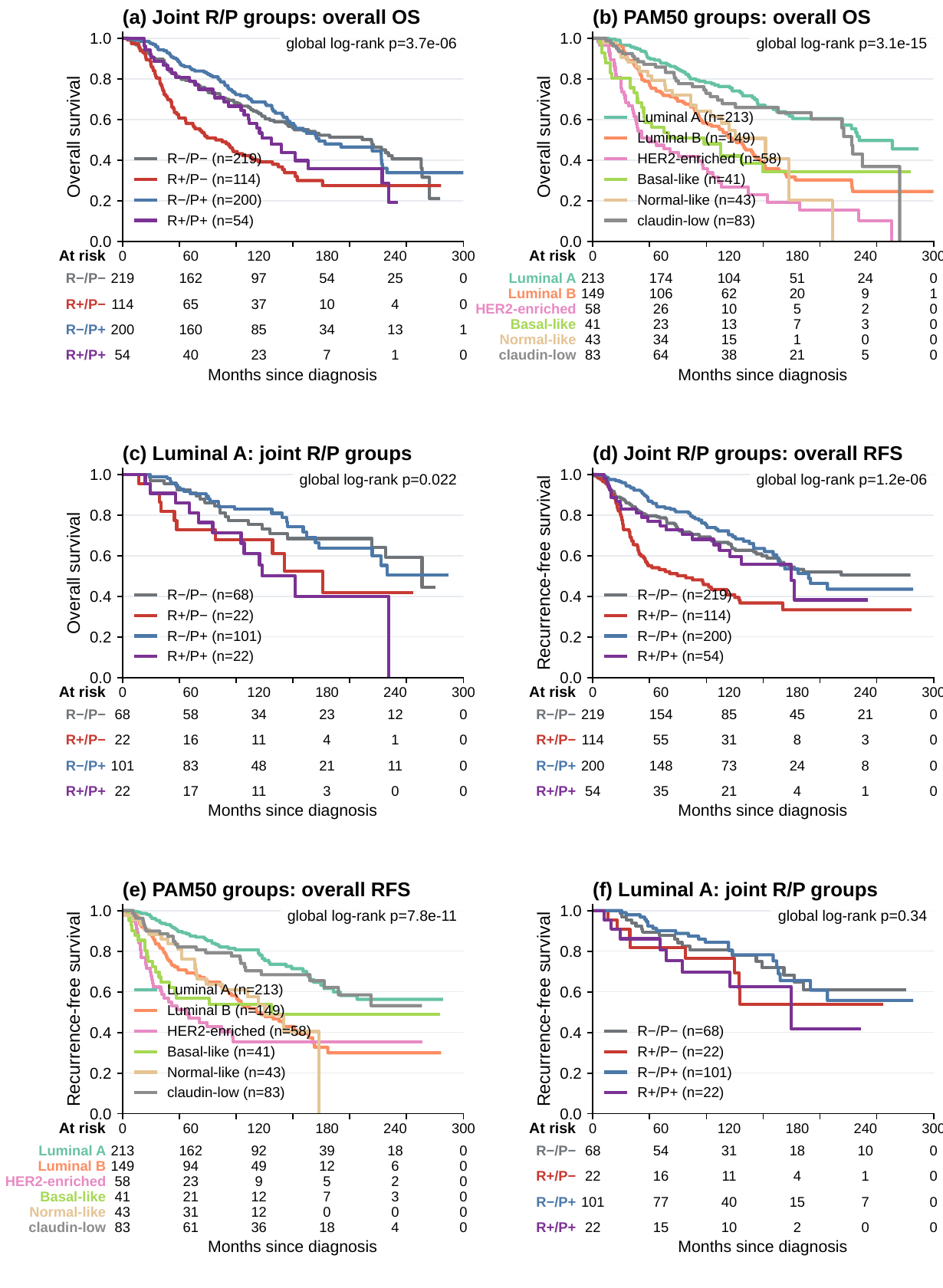}
\caption{\textbf{Extended Data Figure 6 | Comparison of joint R/P carriage groups and PAM50 survival separation.} \textbf{(a,b)} Overall-survival curves for the four joint R/P groups and PAM50 groups, respectively. \textbf{(c)} Joint R/P groups within PAM50 Luminal A tumors. \textbf{(d,e)} Corresponding recurrence-free-survival curves in the complete cohort. \textbf{(f)} Recurrence-free survival within Luminal A. Numbers beneath each panel denote patients at risk; p-values are global log-rank tests.}
\label{fig:extended-rp-joint-survival}
\end{figure}

\begin{figure}[p!]
\centering
\includegraphics[width=0.92\linewidth]{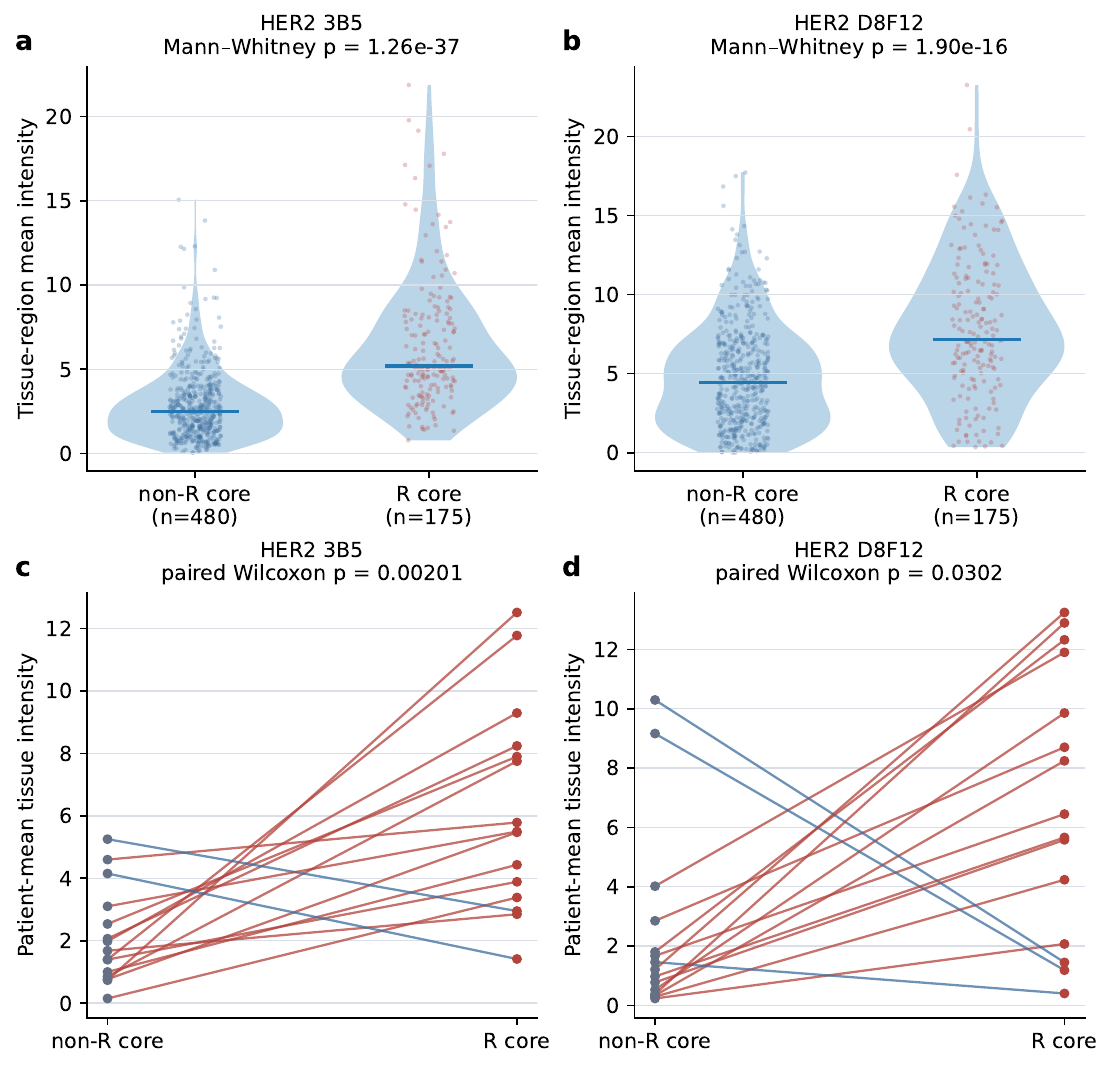}
\caption{\textbf{Extended Data Figure 7 | Core-level HER2 intensity and within-patient R-core comparison.} \textbf{(a,b)} Tissue-mask-restricted mean HER2 intensity for 480 non-R cores and 175 R cores. Points show individual cores and violins show the distributions. Two-sided Mann--Whitney tests treat cores as independent and do not account for within-patient correlation. \textbf{(c,d)} Paired patient-level comparison among 15 patients with both R and non-R cores. Each line connects the mean across a patient's non-R cores to the mean across their R cores; red and blue indicate increases and decreases, respectively. Paired differences for each antibody clone were assessed with exact two-sided Wilcoxon signed-rank tests.}
\label{fig:ed-her2-core-tissue}
\end{figure}

\clearpage
\section*{Supplementary Methods}
\subsection*{1.1 Nonrecursive pretraining ablation}

The nonrecursive in64 model retained the 32-block, 1,024-dimensional top-level masked autoregressive encoder and its $16\times16$ token grid, but replaced the lower recursive decoder and auxiliary guiding-pixel objective with direct prediction of independent 256-bin intensity distributions for each pixel and channel in a masked $4\times4$ patch. For this comparison, we extracted frozen embeddings from both models after 341 epochs and evaluated them on the same observations and splits within each task. The full-model scores below come from this paired analysis and differ from the original six-encoder benchmark in Fig.~3. In 10-class spatial-niche classification, the recursive model achieved higher held-out accuracy with both a random forest (63.91\% versus 62.21\%) and a multilayer perceptron (59.79\% versus 56.73\%). For 32 cell phenotypes, mean balanced accuracy was 23.95\% for the full model and 25.56\% for the nonrecursive model. The direction of the difference therefore varied by task. This comparison assesses the recursive decoder and guiding objective jointly. Supplementary Table S9 reports an exploratory patient-level comparison.

\begin{figure}[H]
\centering
\includegraphics[width=0.98\linewidth]{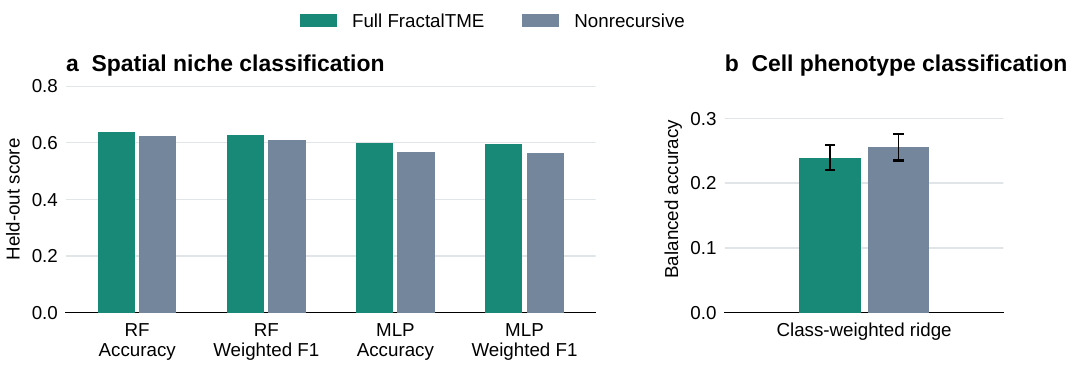}
\caption{\textbf{Extended Data Figure 8 | Direct nonrecursive ablation of FractalTME pretraining in METABRIC.}
\textbf{a,} Accuracy and weighted F1 for random forest (RF) and multilayer perceptron (MLP) classifiers trained on frozen in64 embeddings to predict 10 spatial niches. Of 211,939 labeled cells, 42,388 were held out by complete 128-pixel tissue fields. Values are point estimates from a single split.
\textbf{b,} Balanced accuracy for class-weighted ridge classification of 32 cell phenotypes in 778,992 cells from 716 METABRIC patients. Bars and error bars show the mean and s.d. over the five patient-grouped folds shared by both models.}
\label{fig:ed-recursive-ablation}
\end{figure}

%% file: supplementary_tables_current.tex
\subsection*{Supplementary Table S1. Cohorts and FractalTME model settings}

\begin{table}[p]
\centering
\scriptsize
\renewcommand{\arraystretch}{1.2}
\resizebox{\linewidth}{!}{%
\begin{tabular}{llcrrrlrr}
\toprule
Cohort & Disease & Platform & Regions & \makecell[r]{Clinical-linked\\patients} & Markers & \makecell[l]{Available cell\\annotations} & \makecell[r]{128-pixel\\fields} & \makecell[r]{Cells available\\for analysis} \\
\midrule
METABRIC & Breast cancer & IMC & 794 & 611 & 39 & \makecell[l]{32 phenotypes;\\10 spatial niches} & 10,817 & \makecell[r]{969,381 (in64);\\856,170 (in256)} \\
Brain & \makecell[l]{Glioma and\\brain metastasis} & IMC & 393 & 185 & 24 & 19 cell types & 17,044 & \makecell[r]{1,713,874 total;\\244,650 labeled} \\
Lung & \makecell[l]{Non-small cell\\lung cancer} & IMC & 416 & 416 & 18 & 17 released cell types & 16,410 & \makecell[r]{Cell boundaries\\mapped to tile labels} \\
CRC & Colorectal cancer & CODEX & 140 & 35 & 57 & \makecell[l]{29 cell types;\\9 neighborhoods} & 18,844 & 258,385 annotated \\
\bottomrule
\end{tabular}%
}
\caption{\textbf{Supplementary Table S1a | Cohort composition and processed analysis units.} Figure~1c counts 1,355 imaged patients and 1,865 tissue samples across METABRIC (718 patients, 794 samples), Brain (186, 395), Lung (416, 536) and CRC (35, 140). The columns here count 1,247 patients linked to clinical data and 1,743 regions that entered preprocessing. Of the 718 METABRIC identifiers, 716 contributed matched observations to the cell-type benchmark. Of the 611 linked to the clinical release, 608 had complete overall-survival data and 609 had complete recurrence-free-survival data. The field counts are the number of tiles after tissue masking. METABRIC cell totals correspond to the two reported encoder variants; 211,939 in64 cells had a spatial niche label for the principal niche benchmark. Brain cell counts distinguish all released cells from those with a non-missing cell-type label. For lung, released cell-boundary indices and 17 cell-type labels were mapped to the common 128-pixel fields for tile-level classification.}
\label{tab:supp-cohort-settings}
\end{table}

\begin{table}[p]
\centering
\scriptsize
\renewcommand{\arraystretch}{1.15}
\resizebox{\linewidth}{!}{%
\begin{tabular}{llllrrrr}
\toprule
Cohort / variant & Recursive architecture & Source $\rightarrow$ network input & Extracted output & Checkpoint epoch & Batch & Base LR & Warm-up \\
\midrule
METABRIC in64 & MAR--MAR--AR; 32/8/3 blocks & $128^2\rightarrow64^2$; $64\rightarrow4\rightarrow1$ & $16\times16$ grid, 1,024-d tokens & 344 & 16 & $5\times10^{-5}$ & 40 \\
METABRIC in256 & MAR--MAR--MAR--AR; 32/8/4/1 blocks & $128^2\rightarrow256^2$; $256\rightarrow16\rightarrow4\rightarrow1$ & $16\times16$ grid, 1,024-d tokens & 210 & 4 & $1\times10^{-3}$ & 0 \\
Brain in256 & MAR--MAR--MAR--AR; 32/8/4/1 blocks & $128^2\rightarrow256^2$; $256\rightarrow16\rightarrow4\rightarrow1$ & $16\times16$ grid, 1,024-d tokens & 80$^{a}$ & 4 & $1\times10^{-3}$ & 0 \\
Lung in64 & MAR--MAR--AR; 32/8/3 blocks & $128^2\rightarrow64^2$; $64\rightarrow4\rightarrow1$ & $16\times16$ grid, 1,024-d tokens & 280$^{b}$ & 16 & $5\times10^{-5}$ & 40 \\
CRC in64 & MAR--MAR--AR; 32/8/3 blocks & $128^2\rightarrow64^2$; $64\rightarrow4\rightarrow1$ & $16\times16$ grid, 1,024-d tokens & 220$^{c}$ & 8 & $5\times10^{-4}$ & 0 \\
\bottomrule
\end{tabular}%
}
\caption{\textbf{Supplementary Table S1b | Cohort-specific FractalTME training and representation settings.} Recursive size lists give the spatial side length passed to successive modules; both variants produce a $16\times16$ level-0 token grid as $64/4=256/16=16$. The in64 transformer widths were 1,024/512/128 with 16/8/4 attention heads; in256 widths were 1,024/512/256/64 with 16/8/4/4 heads. All models used AdamW, weight decay 0.05, cosine learning-rate decay, attention and projection dropout 0.1, gradient clipping at 3.0 and seed 0. Per-sample mask ratios were drawn from a normal distribution with location 1.0 and scale 0.25 truncated to $[0,1]$. The training budget was 400 epochs; the table reports the checkpoint used to extract the representations in the manuscript. $^{a}$The Brain run continued to approximately epoch 90, but the last checkpoint retained for extraction was epoch 80. $^{b}$The Lung log reached epoch 289 and the retained periodic checkpoint was epoch 280. $^{c}$The CRC continuation reached epoch 229 and the retained periodic checkpoint was epoch 220. The METABRIC in64 training log reached epoch 343 (344 epochs counting from zero). The paired in64 ablation used checkpoint 340 (341 epochs) for both models. Frozen in256 representations used the epoch-210 checkpoint. Reconstruction used a separately adapted checkpoint (Supplementary Table S2c).}
\label{tab:supp-model-settings}
\end{table}

\clearpage

\subsection*{Supplementary Table S2. Whole-marker reconstruction in METABRIC and CycIF}

\begin{table}[!ht]
\centering
\small
\resizebox{\textwidth}{!}{%
\begin{tabular}{lrrrrrr}
\toprule
Target & FractalTME & VirTues & CANVAS & ViT-MAE & KRONOS & ResNet-50 \\
\midrule
CD8 & \textbf{0.5229} & 0.4838 & -0.0691 & 0.0594 & 0.0683 & 0.0375 \\
CXCL12 & \textbf{0.6994} & 0.6568 & 0.3058 & 0.1405 & 0.1205 & 0.0592 \\
HER2 (D8F12) & \textbf{0.5492} & 0.4805 & 0.0716 & 0.1173 & 0.1250 & 0.0646 \\
Ki-67 & \textbf{0.2799} & 0.1543 & 0.0600 & 0.0450 & 0.0587 & 0.0271 \\
panCK & \textbf{0.8597} & 0.1134 & 0.5030 & 0.2340 & 0.1258 & 0.0684 \\
\midrule
Five-marker mean & \textbf{0.5822} & 0.3778 & 0.1743 & 0.1192 & 0.0996 & 0.0514 \\
All-37-marker mean & \textbf{0.4736} & 0.3539 & 0.0746 & 0.0302 & 0.0631 & 0.0273 \\
\bottomrule
\end{tabular}
}
\caption{\textbf{Supplementary Table S2a | Task-adapted whole-marker reconstruction in METABRIC.} Values are masked-pixel $R^2$ on a common $64\times64$ scoring grid. The complete target channel was absent from the encoder input and used only as supervision. The reconstruction split included 430 training patients (6,208 tiles) and 143 locked-test patients (2,101 tiles). The in256 backbone had seen unlabeled images from all 143 test patients during self-supervised pretraining. They were held out of task-specific training and selection. FractalTME was evaluated once after its unified checkpoint was frozen on a separate development split. ViT-MAE and CANVAS encoders and decoders were adapted for ten epochs using training patients only; KRONOS and ResNet-50 encoders were frozen while marker-conditioned heads were fitted for ten epochs. VirTues used its official encoder-decoder without METABRIC split-specific fine-tuning. The five individual rows correspond to panel b; the final row summarizes all 37 markers shown in panel c.}
\label{tab:supp-task-adapted-imputation}
\end{table}

\begin{table}[p]
\centering
\scriptsize
\resizebox{\textwidth}{!}{%
\begin{tabular}{lrrrrrr}
\toprule
Target & FractalTME & VirTues & CANVAS & ViT-MAE & KRONOS & ResNet-50 \\
\midrule
SMA & \textbf{0.6570} & 0.6242 & 0.1529 & 0.0044 & 0.3212 & 0.4567 \\
CK5 & \textbf{0.6753} & 0.6049 & 0.1578 & 0.0035 & 0.3773 & 0.4750 \\
CK8-18 & \textbf{0.8057} & 0.7403 & -0.1125 & 0.0172 & 0.2674 & 0.4249 \\
CD68 & 0.6551 & \textbf{0.6575} & -0.2060 & -0.0017 & 0.3780 & 0.4803 \\
CD3 & \textbf{0.6622} & 0.4791 & 0.0379 & 0.0378 & 0.2076 & 0.1071 \\
Podoplanin & 0.7566 & \textbf{0.7702} & -0.1947 & 0.0148 & 0.3634 & 0.5005 \\
PD-1 & \textbf{0.6639} & 0.5038 & 0.1009 & 0.0362 & 0.4254 & 0.3483 \\
FOXP3 & 0.6444 & \textbf{0.7264} & -0.0547 & 0.0272 & 0.2825 & 0.1138 \\
CD20 & \textbf{0.5621} & 0.5501 & 0.0367 & 0.0336 & 0.1573 & 0.1221 \\
ER & 0.5945 & \textbf{0.7586} & -0.0551 & 0.0238 & 0.1988 & 0.1863 \\
CD8 & 0.7795 & \textbf{0.7877} & 0.0864 & 0.0219 & 0.3387 & 0.5224 \\
Ki-67 & 0.6964 & \textbf{0.7195} & 0.2291 & 0.0087 & 0.3631 & 0.4253 \\
CD4 & 0.6735 & \textbf{0.6932} & 0.0747 & 0.0240 & 0.1765 & 0.1799 \\
CD31-vWF & \textbf{0.3835} & 0.3393 & -0.0616 & 0.0226 & 0.2183 & 0.1820 \\
c-Caspase3c-PARP & \textbf{0.8291} & 0.8040 & 0.1229 & 0.0287 & 0.3470 & 0.5243 \\
\midrule
All-15-marker mean & \textbf{0.6693} & 0.6506 & 0.0210 & 0.0202 & 0.2948 & 0.3366 \\
\bottomrule
\end{tabular}
}
\caption{\textbf{Supplementary Table S2b | Patient-disjoint CycIF whole-marker transfer test.} Values are masked-pixel Pearson correlations on the same $64\times64$ scoring grid across 44 locked-test patients (44 scenes; 3,342 tiles). The first five complete CycIF scenes came from five different patients and were used only as a separate external-development partition; there was no patient overlap. The target marker was absent before encoding for every method, and no target value from the locked partition was used for fitting, selection or calibration. FractalTME had the highest unweighted mean and was individually highest for eight of 15 markers; VirTues was highest for the other seven. Bold denotes the best value in each row.}
\label{tab:supp-cycif-marker-reconstruction}
\end{table}

\begin{table}[p]
\centering
\scriptsize
\renewcommand{\arraystretch}{1.04}
\resizebox{\linewidth}{!}{%
\begin{tabular}{p{0.14\linewidth}p{0.18\linewidth}p{0.24\linewidth}p{0.18\linewidth}p{0.18\linewidth}}
\toprule
Method & Initialization & METABRIC reconstruction adaptation & Native representation and target handling & CycIF deployment \\
\midrule
FractalTME & METABRIC in256 checkpoint pretrained on the full imaging cohort & Three-level hierarchical fusion, spatial--marker factorized decoder and mask-aware residual paths adapted on 430 training patients; a single 37-marker checkpoint, after development-selected fine-tuning on weaker marker subsets, was frozen on 143 development patients & $16\times16$ top grid of 1,024-d tokens plus explicitly fused deeper MAR features; complete target channel absent; common $64\times64$ scoring grid & Separate 15-marker checkpoint trained on METABRIC plus CRC, Brain and Lung tiles with a mixture of marker, niche and independent masks; five CycIF development patients used only for configuration selection; no CycIF training gradient \\
VirTues & Released \texttt{virtues-sp32}; 32-cohort pretraining corpus included METABRIC & No METABRIC split-specific adaptation & Official encoder--decoder; $4\times4$ marker-token grid; complete target absent & Released encoder--decoder applied directly; no locked-test fitting or calibration \\
CANVAS & Cohort-specific METABRIC masked-autoencoder checkpoint & Encoder and native MAE decoder adapted for ten epochs on the same 430 training patients & $14\times14$ grid of 1,024-d tokens after $128^2\!\rightarrow224^2$ resizing; complete target absent & METABRIC-adapted component transferred without CycIF target fitting \\
ViT-MAE & Cohort-specific METABRIC masked-autoencoder checkpoint & Encoder and MAE decoder adapted for ten epochs on the same 430 training patients & $8\times8$ grid of 256-d tokens after $128^2\!\rightarrow64^2$ resizing; complete target absent & METABRIC-adapted component transferred without CycIF target fitting \\
KRONOS & Released ViT-S/16 checkpoint & Encoder frozen; marker-conditioned head fitted for ten epochs on the same training patients & $8\times8$ grid of 384-d tokens; target image and marker token omitted & METABRIC-fitted head transferred without CycIF target fitting \\
ResNet-50 & ImageNet-1K checkpoint with mean-RGB initialization for multichannel input & Encoder frozen; marker-conditioned head fitted for ten epochs on the same training patients & $7\times7$ layer-4 map of 2,048-d features after $128^2\!\rightarrow224^2$ resizing; target absent & METABRIC-fitted head transferred without CycIF target fitting \\
\bottomrule
\end{tabular}
}
\caption{\textbf{Supplementary Table S2c | Training and evaluation audit for whole-marker reconstruction.} Every method used the same METABRIC patient split, 37 target markers, complete target-channel removal, test tiles and $64\times64$ scoring grid. The comparison deliberately reports method-specific released or native adaptation protocols; it is not matched for pretraining-corpus size, trainable-parameter count or optimization budget. The METABRIC and CycIF results for FractalTME came from distinct task-adapted checkpoints: the former was optimized specifically for 37-marker whole-channel masking, whereas the latter used a 15-marker multi-cohort, multi-mask configuration selected on the five-patient CycIF development partition. The CycIF locked test contained 44 patients and received no target-dependent fitting, selection or calibration. Machine-readable checkpoint, split and dimension audits are included in Source Data.}
\label{tab:supp-reconstruction-fairness}
\end{table}

\clearpage

\subsection*{Supplementary Table S3. Adjusted Cox sensitivity analysis for the FractalTME spatial states}

R and P were entered simultaneously in every additive model. For binary carriage,
R$^{-}$ and P$^{-}$ are the respective referent groups; the R HR compares R$^{+}$
with R$^{-}$ conditional on P and the listed covariates, and conversely for P.
Clinical except PAM50 comprises age, clinical HER2 and ER status, Nottingham Prognostic Index and
lymph-node status; full clinical adds PAM50. LTME-count models additionally adjust
for the log$_2$ total number of sampled LTMEs. All state calls use sample-aware
grouping by patient, tissue core and within-core tile index.

\begin{table}[!ht]
\centering
\scriptsize
\begin{tabular}{p{0.41\linewidth}lrrr}
\toprule
Adjustment & Feature & HR & 95\% CI & $p$ \\
\midrule
Age & R & \textbf{1.61} & \textbf{[1.26--2.05]} & \textbf{0.00013} \\
 & P & 0.80 & [0.63--1.01] & 0.061 \\
Clinical except PAM50 & R & \textbf{1.41} & \textbf{[1.09--1.81]} & \textbf{0.0086} \\
 & P & 1.06 & [0.82--1.37] & 0.647 \\
Full clinical including PAM50 & R & \textbf{1.33} & \textbf{[1.03--1.71]} & \textbf{0.031} \\
 & P & 1.07 & [0.83--1.38] & 0.610 \\
Full clinical + LTME count & R & \textbf{1.30} & \textbf{[1.01--1.69]} & \textbf{0.045} \\
 & P & 1.04 & [0.81--1.35] & 0.742 \\
\bottomrule
\end{tabular}
\caption{\textbf{Supplementary Table S3 | Adjusted Cox sensitivity analysis for the FractalTME spatial states.} Results are from the shared 587-patient METABRIC imaging--PAM50 cohort. R and P are included simultaneously in every additive model.}
\label{tab:supp-cox-sensitivity}
\end{table}

\subsection*{Supplementary Table S4. Cohort-wide prognostic discrimination}

Five-fold cross-validated IPCW c-index and time-dependent AUC were evaluated in
the same 587-patient cohort. The shared clinical base comprises age, clinical HER2 and ER status,
Nottingham Prognostic Index and lymph-node status. Values are mean $\pm$ s.d.

\begin{table}[!ht]
\centering
\small
\begin{tabular}{lrrr}
\toprule
Feature & IPCW c-index & AUC @ 5-yr & AUC @ 10-yr \\
\midrule
\multicolumn{4}{l}{\textit{Shared clinical base excluding PAM50}} \\
Clinical except PAM50 & 0.653 $\pm$ 0.051 & 0.753 $\pm$ 0.041 & 0.763 $\pm$ 0.027 \\
Clinical except PAM50 + R & 0.655 $\pm$ 0.051 & 0.749 $\pm$ 0.048 & 0.758 $\pm$ 0.021 \\
Clinical except PAM50 + P & 0.651 $\pm$ 0.052 & 0.749 $\pm$ 0.044 & 0.759 $\pm$ 0.029 \\
Clinical except PAM50 + R + P & 0.654 $\pm$ 0.050 & 0.745 $\pm$ 0.052 & 0.756 $\pm$ 0.024 \\
\midrule
\multicolumn{4}{l}{\textit{Same clinical base with PAM50}} \\
\textbf{Clinical + PAM50} & \textbf{0.680 $\pm$ 0.054} & \textbf{0.771 $\pm$ 0.041} & \textbf{0.786 $\pm$ 0.035} \\
Clinical + PAM50 + R & 0.676 $\pm$ 0.049 & 0.767 $\pm$ 0.042 & 0.781 $\pm$ 0.025 \\
Clinical + PAM50 + P & 0.679 $\pm$ 0.054 & 0.767 $\pm$ 0.044 & 0.784 $\pm$ 0.035 \\
Clinical + PAM50 + R + P & 0.678 $\pm$ 0.050 & 0.765 $\pm$ 0.045 & 0.781 $\pm$ 0.026 \\
\bottomrule
\end{tabular}
\caption{\textbf{Supplementary Table S4 | Head-to-head cohort-wide prognostic discrimination.} The clinical-plus-PAM50 model had the highest mean overall-survival c-index and time-dependent AUC at both horizons. Adding R or P to that model did not improve either metric.}
\label{tab:supp-prognostic-cindex}
\end{table}

\clearpage
\subsection*{Supplementary Table S5a. METABRIC recurrence-free-survival analysis}

R and P were entered simultaneously in every row. Binary hazard ratios compare
carriers with non-carriers conditional on the other state and the listed
covariates. Clinical except PAM50 comprises age, clinical HER2 and ER status, Nottingham Prognostic
Index and lymph-node status; full clinical adds PAM50. Continuous-fraction
hazard ratios are per s.d. All analyses used 587 patients and 235 events.

\begin{table}[!ht]
\centering
\scriptsize
\setlength{\tabcolsep}{4pt}
\begin{tabular}{p{0.43\linewidth}lrrr}
\toprule
Adjustment or sensitivity definition & Feature & HR & 95\% CI & $p$ \\
\midrule
Unadjusted additive model & R carriage & \textbf{1.79} & \textbf{[1.37--2.33]} & $\mathbf{1.7\times10^{-5}}$ \\
 & P carriage & \textbf{0.76} & \textbf{[0.59--0.99]} & \textbf{0.046} \\
Clinical except PAM50 & R carriage & \textbf{1.39} & \textbf{[1.04--1.85]} & \textbf{0.024} \\
 & P carriage & 0.94 & [0.71--1.24] & 0.669 \\
Full clinical including PAM50 & R carriage & \textbf{1.35} & \textbf{[1.01--1.79]} & \textbf{0.042} \\
 & P carriage & 0.92 & [0.69--1.21] & 0.550 \\
Full clinical + LTME count & R carriage & 1.31 & [0.98--1.75] & 0.065 \\
 & P carriage & 0.89 & [0.67--1.18] & 0.421 \\
Continuous fractions + full clinical + LTME count & R fraction & 1.01 & [0.90--1.15] & 0.834 \\
 & P fraction & 0.89 & [0.76--1.04] & 0.155 \\
\midrule
At least two assigned LTMEs + full clinical + LTME count & R carriage & \textbf{1.54} & \textbf{[1.14--2.09]} & \textbf{0.0052} \\
 & P carriage & 1.07 & [0.79--1.45] & 0.641 \\
At least 5\% of patient LTMEs + full clinical + LTME count & R carriage & 1.33 & [0.99--1.77] & 0.057 \\
 & P carriage & 0.90 & [0.68--1.20] & 0.489 \\
Upper-quartile fraction + full clinical + LTME count & R carriage & \textbf{1.43} & \textbf{[1.06--1.92]} & \textbf{0.019} \\
 & P carriage & 0.86 & [0.61--1.20] & 0.369 \\
\bottomrule
\end{tabular}
\caption{\textbf{Supplementary Table S5a | Joint Cox and carriage-sensitivity analysis for METABRIC recurrence-free survival.} The primary carriage definition is the presence of at least one R- or P-assigned LTME. Alternative thresholds and continuous fractions test robustness to tissue sampling and signature abundance. The 95\% CI for R included 1 after adjustment for LTME count under both the primary definition and the 5\% threshold. The intervals excluded 1 for the two-LTME and upper-quartile definitions.}
\label{tab:supp-rfs-cox}
\end{table}

\clearpage
\subsection*{Supplementary Table S5b. Clinical HER2-negative Luminal A sensitivity analysis}

This sensitivity analysis retained the 204 PAM50 Luminal A tumors annotated as
clinically HER2-negative. All 204 were clinically ER-positive. The joint Cox models
included R and P simultaneously. The fully adjusted model also included age,
Nottingham Prognostic Index, lymph-node status and the log$_2$ number of
sampled LTMEs. HER2 status, ER status and PAM50 were constant in this subset.

\begin{table}[!ht]
\centering
\scriptsize
\resizebox{\linewidth}{!}{%
\begin{tabular}{llrrrrr}
\toprule
Endpoint & Analysis & $n$ (events) & R$^{+}$/R$^{-}$ & HR & 95\% CI & $p$ \\
\midrule
Overall survival & Log-rank & 204 (63) & 40/164 & -- & -- & \textbf{0.0012} \\
 & Unadjusted Cox & 204 (63) & 40/164 & \textbf{2.32} & \textbf{[1.36--3.94]} & \textbf{0.0019} \\
 & Joint R/P Cox & 204 (63) & 40/164 & \textbf{2.32} & \textbf{[1.37--3.95]} & \textbf{0.0019} \\
 & Clinical + LTME-count Cox & 204 (63) & 40/164 & \textbf{2.01} & \textbf{[1.15--3.52]} & \textbf{0.015} \\
\midrule
Recurrence-free survival & Log-rank & 204 (51) & 40/164 & -- & -- & 0.080 \\
 & Unadjusted Cox & 204 (51) & 40/164 & 1.69 & [0.92--3.11] & 0.090 \\
 & Joint R/P Cox & 204 (51) & 40/164 & 1.70 & [0.92--3.12] & 0.089 \\
 & Clinical + LTME-count Cox & 204 (51) & 40/164 & 1.70 & [0.90--3.18] & 0.100 \\
\bottomrule
\end{tabular}
}
\caption{\textbf{Supplementary Table S5b | R carriage within clinically HER2-negative PAM50 Luminal A tumors.} Hazard ratios compare R carriers with non-carriers. The joint model conditions on P carriage; the final model additionally adjusts for age, NPI, lymph-node status and sampled LTME count. The overall-survival association persisted after excluding the nine clinically HER2-positive Luminal A tumors, and the 95\% CI for the adjusted recurrence-free survival HR included 1.}
\label{tab:supp-luma-her2negative}
\end{table}

\subsection*{Supplementary Table S6. Biological and clinical characterization of P}

P carriage denotes at least one P-assigned LTME. Binary $q$ values were
Benjamini--Hochberg adjusted across the nine clinical--treatment attributes or
the five prespecified genes. Rows with treatment attribute indicate treatment receipt.

\begin{table}[!ht]
\centering
\scriptsize
\resizebox{\linewidth}{!}{%
\begin{tabular}{lrrrrr}
\toprule
Attribute & P$^{+}$ positive / $n$ (\%) & P$^{-}$ positive / $n$ (\%) & OR & 95\% CI & BH $q$ \\
\midrule
Clinical ER-positive & 235/254 (92.5) & 226/333 (67.9) & 5.86 & [3.48--9.86] & $6.4\times10^{-13}$ \\
PR positive & 170/254 (66.9) & 140/333 (42.0) & 2.79 & [1.99--3.92] & $1.2\times10^{-8}$ \\
Clinical HER2-positive & 15/254 (5.9) & 58/333 (17.4) & 0.30 & [0.16--0.54] & $3.5\times10^{-5}$ \\
PAM50 Luminal A & 123/254 (48.4) & 90/333 (27.0) & 2.54 & [1.80--3.58] & $2.5\times10^{-7}$ \\
Histological grade 3 & 102/250 (40.8) & 212/329 (64.4) & 0.38 & [0.27--0.53] & $4.8\times10^{-8}$ \\
NPI $\geq3.4$ & 167/254 (65.7) & 264/333 (79.3) & 0.50 & [0.35--0.73] & 0.00042 \\
Hormone therapy & 207/254 (81.5) & 206/333 (61.9) & 2.72 & [1.85--4.00] & $3.3\times10^{-7}$ \\
Radiotherapy & 179/254 (70.5) & 235/333 (70.6) & 1.00 & [0.70--1.42] & 1.000 \\
Chemotherapy & 59/254 (23.2) & 121/333 (36.3) & 0.53 & [0.37--0.77] & 0.00091 \\
\bottomrule
\end{tabular}%
}
\caption{\textbf{Supplementary Table S6a | Clinical and treatment attributes of P carriage.} Odds ratios compare P carriers with non-carriers. Exact two-sided Fisher $p$ values were used for multiplicity correction.}
\label{tab:supp-p-clinical}
\end{table}

All 587 imaging patients had mutation calls. Adjusted models used 579 complete
cases with age, clinical ER and HER2 status, NPI, grade and PAM50. Eight patients lacked grade. Fraction effects are
reported per s.d.; adjusted $q$ values were calculated across the five genes
separately for carriage and fraction models.

\begin{table}[!ht]
\centering
\scriptsize
\resizebox{\linewidth}{!}{%
\begin{tabular}{lrrrrr}
\toprule
Gene & P$^{+}$ mutated / $n$ (\%) & P$^{-}$ mutated / $n$ (\%) & Unadjusted OR [95\% CI], $q$ & Adjusted carriage OR [95\% CI], $q$ & Adjusted fraction OR [95\% CI], $q$ \\
\midrule
PIK3CA & 118/254 (46.5) & 125/333 (37.5) & 1.44 [1.04--2.01], 0.057 & 1.01 [0.70--1.47], 0.942 & 0.85 [0.71--1.02], 0.129 \\
TP53 & 46/254 (18.1) & 151/333 (45.3) & 0.27 [0.18--0.39], $1.0\times10^{-11}$ & 0.53 [0.33--0.87], 0.057 & \textbf{0.64 [0.48--0.85], 0.011} \\
GATA3 & 36/254 (14.2) & 33/333 (9.9) & 1.50 [0.91--2.48], 0.15 & 0.90 [0.52--1.56], 0.942 & 1.15 [0.91--1.46], 0.239 \\
MAP3K1 & 34/254 (13.4) & 19/333 (5.7) & 2.55 [1.42--4.59], 0.0050 & 2.07 [1.09--3.92], 0.064 & \textbf{1.42 [1.10--1.83], 0.019} \\
CDH1 & 22/254 (8.7) & 23/333 (6.9) & 1.28 [0.70--2.35], 0.44 & 0.91 [0.47--1.74], 0.942 & 0.77 [0.54--1.10], 0.189 \\
\bottomrule
\end{tabular}%
}
\caption{\textbf{Supplementary Table S6b | Exploratory mutation associations of the P spatial state.} Unadjusted and covariate-adjusted associations are shown for all prespecified genes. The two adjusted fraction associations surviving the five-gene false-discovery-rate correction are highlighted.}
\label{tab:supp-p-mutations}
\end{table}

\begin{table}[!ht]
\centering
\small
\resizebox{\linewidth}{!}{%
\begin{tabular}{lrrrr}
\toprule
Continuous attribute & $n$ & P$^{+}$ median & P$^{-}$ median & Rank-biserial effect; BH $q$ \\
\midrule
Nottingham Prognostic Index & 587 & 4.042 & 4.060 & $-0.180$; 0.00028 \\
Histological grade & 579 & 2.0 & 3.0 & $-0.239$; $9.6\times10^{-8}$ \\
Nonsynonymous mutation burden & 587 & 3.923 & 5.230 & $-0.052$; 0.28 \\
\bottomrule
\end{tabular}
}
\caption{\textbf{Supplementary Table S6c | Continuous clinical and genomic attributes of P carriage.} Two-sided Mann--Whitney tests were adjusted across the three displayed attributes. The full PAM50 distribution also differed between P carriers and non-carriers ($\chi^2=50.3$, $p=1.2\times10^{-9}$; Cramer's $V=0.293$).}
\label{tab:supp-p-continuous}
\end{table}

\subsection*{Supplementary Table S7. Numerical downstream benchmark results}

The following tables provide the exact values underlying Fig.~3. Encoder colors
and ordering are fixed across all panels. Patient-level entries are mean five-fold
scores from the best of the same prespecified downstream classifier set available
to each encoder. Spatial niche and cross-core transfer entries use the fixed
held-out evaluations described in Methods.

\begin{table}[!ht]
\centering
\scriptsize
\begin{tabular}{lrrrrr}
\toprule
Feature & $n$ cells & RF accuracy & RF F1(w) & MLP accuracy & MLP F1(w) \\
\midrule
\textbf{FractalTME} & 211,939 & \textbf{0.623} & \textbf{0.614} & \textbf{0.567} & \textbf{0.564} \\
ViT-MAE & 211,939 & 0.497 & 0.505 & 0.534 & 0.530 \\
CANVAS & 169,582 & 0.506 & 0.481 & 0.494 & 0.483 \\
ResNet-50 & 169,582 & 0.351 & 0.275 & 0.231 & 0.226 \\
KRONOS & 169,582 & 0.516 & 0.503 & 0.490 & 0.484 \\
VirTues & 169,582 & 0.542 & 0.534 & 0.520 & 0.513 \\
Raw markers & 211,939 & 0.490 & 0.451 & 0.496 & 0.470 \\
PCA(markers) & 211,939 & 0.476 & 0.435 & 0.496 & 0.473 \\
\bottomrule
\end{tabular}
\caption{\textbf{Supplementary Table S7a | Ten-class TME-niche prediction in METABRIC.} Accuracy and weighted F1 are reported for random-forest (RF) and multilayer-perceptron (MLP) heads. Complete 128-pixel tiles were held out. Tile-level encoders were mapped back to cells and therefore had 169,582 evaluable cells, compared with 211,939 for the cell-level representations.}
\label{tab:supp-downstream-tme}
\end{table}

\begin{table}[!ht]
\centering
\scriptsize
\resizebox{\linewidth}{!}{%
\begin{tabular}{llrrrrrr}
\toprule
Task & Metric & FractalTME & ViT-MAE & CANVAS & ResNet-50 & KRONOS & VirTues \\
\midrule
PAM50 subtype (6 classes) & Accuracy & \textbf{0.452} & 0.380 & 0.385 & 0.329 & 0.380 & 0.398 \\
5-year RFS event & AUROC & \textbf{0.648} & 0.608 & 0.623 & 0.596 & 0.614 & 0.610 \\
5-year all-cause mortality & AUROC & \textbf{0.614} & 0.598 & 0.582 & 0.554 & 0.563 & 0.588 \\
Grade 3 versus 1/2 & AUROC & \textbf{0.796} & 0.771 & 0.789 & 0.612 & 0.759 & 0.774 \\
PR status & AUROC & \textbf{0.654} & 0.642 & 0.633 & 0.521 & 0.611 & 0.648 \\
ER status$^{\dagger}$ & Accuracy & \textbf{0.833} & 0.802 & 0.800 & 0.800 & 0.798 & 0.823 \\
HER2 status & Accuracy & \textbf{0.906} & 0.878 & 0.882 & 0.877 & 0.880 & 0.878 \\
PIK3CA mutation & AUROC & \textbf{0.621} & 0.581 & 0.570 & 0.534 & 0.549 & 0.586 \\
TP53 mutation & AUROC & \textbf{0.748} & 0.722 & 0.743 & 0.588 & 0.710 & 0.736 \\
GATA3 mutation & AUROC & 0.654 & \textbf{0.663} & 0.627 & 0.533 & 0.651 & 0.643 \\
MAP3K1 mutation & AUROC & \textbf{0.628} & 0.598 & 0.594 & 0.483 & 0.581 & 0.624 \\
CDH1 mutation & AUROC & \textbf{0.680}$^{\ddagger}$ & 0.649 & 0.678 & 0.459 & 0.633 & 0.671 \\
\bottomrule
\end{tabular}%
}
\caption{\textbf{Supplementary Table S7b | Patient-level phenotype, mutation and clinical-endpoint prediction in METABRIC.} PAM50, ER and HER2 included 608, 600 and 608 patients, respectively; grade and PR included 598 and 608. Five-year RFS included 551 patients (147 events), and five-year all-cause mortality included 579 (138 deaths); event-free controls had at least five years of follow-up. Mutation tasks used the common 609-patient sequenced cohort; positive counts were 244 PIK3CA, 197 TP53, 69 GATA3, 53 MAP3K1 and 45 CDH1. Mutation status denotes at least one non-silent somatic mutation versus sequenced wild type. $^{\dagger}$FractalTME and VirTues ER accuracies are from the final-layer nested head-to-head analysis (five outer and three inner patient folds with joint head selection); the remaining ER baselines retain the common five-fold evaluation. $^{\ddagger}$For CDH1, the native FractalTME $16\times16$ token-grid spatial readout was retained to preserve spatial organization that would otherwise be lost during global pooling; the other mutation entries use common mean-and-standard-deviation pooling.}
\label{tab:supp-downstream-patient}
\end{table}

\begin{table}[!ht]
\centering
\small
\begin{tabular}{lrrrr}
\toprule
Embedding & A $\rightarrow$ B accuracy & A $\rightarrow$ B F1(w) & B $\rightarrow$ A accuracy & B $\rightarrow$ A F1(w) \\
\midrule
\textbf{FractalTME} & \textbf{0.385} & \textbf{0.320} & \textbf{0.362} & \textbf{0.299} \\
ViT-MAE & 0.348 & 0.270 & 0.330 & 0.254 \\
CANVAS & 0.276 & 0.208 & 0.278 & 0.200 \\
ResNet-50 & 0.243 & 0.146 & 0.241 & 0.154 \\
KRONOS & 0.257 & 0.164 & 0.258 & 0.180 \\
VirTues & 0.259 & 0.180 & 0.256 & 0.184 \\
\bottomrule
\end{tabular}
\caption{\textbf{Supplementary Table S7c | Cross-core cell-type transfer in CRC CODEX.} Random-forest classifiers were trained on one tissue-microarray core and evaluated on the paired core from the same 35 patients. All encoders used the same tiles, labels and classifier.}
\label{tab:supp-downstream-crc}
\end{table}

\begin{table}[!ht]
\centering
\small
\resizebox{\linewidth}{!}{%
\begin{tabular}{lrrrr}
\toprule
Encoder & METABRIC, 32 phenotypes & CRC, 13 types & Brain, 17 types & Lung, 10 types \\
\midrule
\textbf{FractalTME} & 0.223 $\pm$ 0.015 & \textbf{0.540 $\pm$ 0.050} & 0.162 $\pm$ 0.013 & \textbf{0.765 $\pm$ 0.033} \\
ViT-MAE & 0.197 $\pm$ 0.024 & 0.531 $\pm$ 0.044 & \textbf{0.192 $\pm$ 0.024} & 0.711 $\pm$ 0.037 \\
CANVAS & 0.220 $\pm$ 0.006 & 0.255 $\pm$ 0.038 & 0.160 $\pm$ 0.023 & 0.274 $\pm$ 0.036 \\
ResNet-50 & 0.044 $\pm$ 0.007 & 0.090 $\pm$ 0.012 & 0.082 $\pm$ 0.008 & 0.242 $\pm$ 0.025 \\
KRONOS & 0.181 $\pm$ 0.011 & 0.220 $\pm$ 0.022 & 0.172 $\pm$ 0.013 & 0.297 $\pm$ 0.027 \\
VirTues & \textbf{0.276 $\pm$ 0.012} & 0.226 $\pm$ 0.031 & 0.192 $\pm$ 0.020 & 0.319 $\pm$ 0.029 \\
\bottomrule
\end{tabular}%
}
\caption{\textbf{Supplementary Table S7d | Cross-patient cell-type classification.} Values are mean balanced accuracy $\pm$ s.d. over five identical grouped folds for each encoder. METABRIC used 778,992 matched cells from 716 image-covered patient identifiers; CRC used 11,216 matched fields from 35 patients; Brain used 184,530 matched cells from 185 patients; Lung used 14,951 matched fields from 414 samples. CRC and Lung fields contained at least three annotated cells and were labeled by the dominant biological cell type. In METABRIC and Brain, FractalTME and ViT-MAE used native cell representations and the other encoders were mapped from the containing field. All methods used the same fixed class-weighted ridge probe. The released VirTues checkpoint was pretrained on a corpus that included METABRIC.}
\label{tab:supp-downstream-multicohort-celltype}
\end{table}

\begin{table}[!ht]
\centering
\small
\resizebox{\linewidth}{!}{%
\begin{tabular}{lrrr}
\toprule
Encoder & CRC neighborhood & Brain tile-only cell type & METABRIC tile-only phenotype \\
\midrule
\textbf{FractalTME} & \textbf{0.542 $\pm$ 0.012} & 0.138 $\pm$ 0.027 & 0.326 $\pm$ 0.038 \\
ViT-MAE & 0.527 $\pm$ 0.029 & \textbf{0.177 $\pm$ 0.028} & 0.346 $\pm$ 0.045 \\
CANVAS & 0.267 $\pm$ 0.020 & 0.138 $\pm$ 0.021 & 0.381 $\pm$ 0.033 \\
ResNet-50 & 0.139 $\pm$ 0.006 & 0.069 $\pm$ 0.017 & 0.072 $\pm$ 0.016 \\
KRONOS & 0.214 $\pm$ 0.023 & 0.153 $\pm$ 0.021 & 0.295 $\pm$ 0.028 \\
VirTues & 0.271 $\pm$ 0.020 & 0.157 $\pm$ 0.015 & \textbf{0.471 $\pm$ 0.029} \\
\bottomrule
\end{tabular}%
}
\caption{\textbf{Supplementary Table S7e | Tile-level tissue-context and sensitivity tasks.} Values are mean balanced accuracy $\pm$ s.d. over identical five-fold patient-grouped splits. The CRC task classified nine released cellular-neighborhood labels in 11,666 matched fields. The Brain sensitivity analysis assigned the dominant cell type to each of 15,180 matched 128-pixel fields. The analogous METABRIC sensitivity assigned the dominant released phenotype to 10,684 matched fields; 25 phenotype classes met the prespecified support criteria. These sensitivity analyses place every encoder at the same field resolution and are not substituted for the native-cell analyses in Supplementary Table S7d.}
\label{tab:supp-downstream-tile-sensitivity}
\end{table}

\begin{table}[!ht]
\centering
\small
\resizebox{\linewidth}{!}{%
\begin{tabular}{lrrrrrr}
\toprule
Task (patients) & FractalTME & ViT-MAE & CANVAS & ResNet-50 & KRONOS & VirTues \\
\midrule
Tumor type, four classes (185) & \textbf{0.622 $\pm$ 0.158} & 0.560 $\pm$ 0.099 & 0.503 $\pm$ 0.071 & 0.384 $\pm$ 0.071 & 0.536 $\pm$ 0.073 & 0.462 $\pm$ 0.031 \\
Primary site of brain metastasis (39) & 0.556 $\pm$ 0.171 & 0.656 $\pm$ 0.191 & 0.611 $\pm$ 0.146 & 0.322 $\pm$ 0.134 & 0.678 $\pm$ 0.142 & \textbf{0.706 $\pm$ 0.172} \\
IDH status (132) & \textbf{0.699 $\pm$ 0.127} & 0.515 $\pm$ 0.237 & 0.553 $\pm$ 0.181 & 0.478 $\pm$ 0.147 & 0.494 $\pm$ 0.131 & 0.695 $\pm$ 0.177 \\
MGMT methylation (135) & 0.528 $\pm$ 0.118 & \textbf{0.537 $\pm$ 0.146} & 0.514 $\pm$ 0.089 & 0.490 $\pm$ 0.093 & 0.501 $\pm$ 0.175 & 0.477 $\pm$ 0.086 \\
GBM versus brain metastasis (164) & 0.985 $\pm$ 0.024 & \textbf{1.000 $\pm$ 0.000} & 0.990 $\pm$ 0.022 & 0.848 $\pm$ 0.061 & \textbf{1.000 $\pm$ 0.000} & \textbf{1.000 $\pm$ 0.000} \\
\bottomrule
\end{tabular}%
}
\caption{\textbf{Supplementary Table S7f | Patient-level molecular and disease classification in Brain IMC.} Values are mean balanced accuracy $\pm$ s.d. over identical five-fold patient splits using patient-mean representations and the same fixed class-weighted ridge probe. Tumor type comprised glioblastoma, brain metastasis, astrocytoma and glioma of unknown IDH status. IDH included 14 mutant and 118 wild-type tumors. The near-saturated GBM-versus-brain-metastasis task is reported for completeness and is not used to rank encoders. Bold denotes the numerical maximum in each row.}
\label{tab:supp-downstream-brain-patient}
\end{table}

\begin{table}[!ht]
\centering
\small
\resizebox{\linewidth}{!}{%
\begin{tabular}{lrrrrrr}
\toprule
Task (patients) & FractalTME & ViT-MAE & CANVAS & ResNet-50 & KRONOS & VirTues \\
\midrule
TLS/CLR group (35) & 0.550 $\pm$ 0.116 & 0.642 $\pm$ 0.158 & 0.600 $\pm$ 0.143 & 0.375 $\pm$ 0.193 & \textbf{0.650 $\pm$ 0.176} & 0.533 $\pm$ 0.148 \\
Tumor-budding grade (35) & \textbf{0.656 $\pm$ 0.273} & 0.333 $\pm$ 0.088 & 0.444 $\pm$ 0.188 & 0.411 $\pm$ 0.199 & 0.311 $\pm$ 0.139 & 0.533 $\pm$ 0.084 \\
Tumor location (35) & \textbf{0.389 $\pm$ 0.184} & \textbf{0.389 $\pm$ 0.272} & 0.311 $\pm$ 0.183 & 0.356 $\pm$ 0.145 & \textbf{0.389 $\pm$ 0.079} & 0.300 $\pm$ 0.122 \\
Klintrup--Makinen inflammation (35) & 0.743 $\pm$ 0.099 & 0.727 $\pm$ 0.262 & 0.383 $\pm$ 0.279 & 0.533 $\pm$ 0.120 & 0.583 $\pm$ 0.226 & \textbf{0.807 $\pm$ 0.107} \\
High grade (32) & 0.530 $\pm$ 0.158 & 0.610 $\pm$ 0.218 & 0.495 $\pm$ 0.281 & 0.415 $\pm$ 0.162 & 0.635 $\pm$ 0.169 & \textbf{0.680 $\pm$ 0.219} \\
Venous invasion (33) & 0.533 $\pm$ 0.173 & 0.525 $\pm$ 0.214 & 0.442 $\pm$ 0.146 & 0.533 $\pm$ 0.046 & 0.358 $\pm$ 0.124 & \textbf{0.658 $\pm$ 0.217} \\
\bottomrule
\end{tabular}%
}
\caption{\textbf{Supplementary Table S7g | Patient-level pathological classification in CRC CODEX.} Values are mean balanced accuracy $\pm$ s.d. under the same protocol as Supplementary Table S7f. All tasks are exploratory because the cohort contains only 35 patients. Tumor budding comprised three released grades; tumor location comprised left, right and rectum. MSI was not evaluated because only four shared patients were positive, below the prespecified minimum of five patients per class. Bold denotes the numerical maximum in each row.}
\label{tab:supp-downstream-crc-patient}
\end{table}

\begin{table}[!ht]
\centering
\small
\resizebox{\linewidth}{!}{%
\begin{tabular}{lrrrrrr}
\toprule
Task (samples) & FractalTME & ViT-MAE & CANVAS & ResNet-50 & KRONOS & VirTues \\
\midrule
Histological pattern, five classes (414) & 0.329 $\pm$ 0.070 & \textbf{0.380 $\pm$ 0.030} & 0.310 $\pm$ 0.054 & 0.363 $\pm$ 0.050 & 0.313 $\pm$ 0.052 & 0.276 $\pm$ 0.050 \\
Advanced stage (413) & 0.508 $\pm$ 0.062 & 0.529 $\pm$ 0.066 & \textbf{0.557 $\pm$ 0.084} & 0.529 $\pm$ 0.033 & 0.515 $\pm$ 0.066 & 0.556 $\pm$ 0.076 \\
Progression status (402) & 0.568 $\pm$ 0.077 & \textbf{0.571 $\pm$ 0.026} & 0.529 $\pm$ 0.046 & 0.464 $\pm$ 0.029 & 0.494 $\pm$ 0.076 & 0.504 $\pm$ 0.015 \\
Smoking status (412) & 0.704 $\pm$ 0.112 & \textbf{0.716 $\pm$ 0.082} & 0.641 $\pm$ 0.100 & 0.563 $\pm$ 0.043 & 0.665 $\pm$ 0.114 & 0.635 $\pm$ 0.042 \\
Pack-years $\geq30$ (343) & 0.559 $\pm$ 0.064 & \textbf{0.578 $\pm$ 0.093} & 0.505 $\pm$ 0.052 & 0.549 $\pm$ 0.079 & 0.517 $\pm$ 0.050 & 0.502 $\pm$ 0.037 \\
\bottomrule
\end{tabular}%
}
\caption{\textbf{Supplementary Table S7h | Patient-level clinical classification in Lung IMC.} Values are mean balanced accuracy $\pm$ s.d. over identical five-fold sample splits using the fixed patient-level probe. The released histological pattern codes were treated as five classes. Advanced stage, progression and smoking variables used their released binary coding; the pack-year task compared at least 30 versus fewer than 30 pack-years among samples with available exposure. These mixed rankings are reported to delimit the scope of representation generalization. Bold denotes the numerical maximum in each row.}
\label{tab:supp-downstream-lung-patient}
\end{table}

\begin{table}[!ht]
\centering
\small
\resizebox{\linewidth}{!}{%
\begin{tabular}{llrrrrrr}
\toprule
Cohort & Endpoint (patients; events) & FractalTME & ViT-MAE & CANVAS & ResNet-50 & KRONOS & VirTues \\
\midrule
METABRIC & Overall survival (608; 296) & \textbf{0.576 $\pm$ 0.035} & 0.574 $\pm$ 0.024 & 0.565 $\pm$ 0.062 & 0.539 $\pm$ 0.044 & 0.554 $\pm$ 0.029 & 0.575 $\pm$ 0.027 \\
METABRIC & Recurrence-free survival (609; 245) & \textbf{0.608 $\pm$ 0.023} & 0.543 $\pm$ 0.038 & 0.552 $\pm$ 0.052 & 0.489 $\pm$ 0.014 & 0.552 $\pm$ 0.036 & 0.532 $\pm$ 0.057 \\
Brain & Overall survival (139; 119) & 0.518 $\pm$ 0.064 & 0.469 $\pm$ 0.076 & 0.417 $\pm$ 0.091 & 0.468 $\pm$ 0.062 & \textbf{0.550 $\pm$ 0.096} & 0.488 $\pm$ 0.056 \\
Brain & Brain-metastasis overall survival (45; 25) & 0.640 $\pm$ 0.096 & \textbf{0.705 $\pm$ 0.074} & 0.564 $\pm$ 0.106 & 0.398 $\pm$ 0.072 & 0.655 $\pm$ 0.224 & 0.492 $\pm$ 0.115 \\
Brain & Local-recurrence-free survival (36; 10) & 0.422 $\pm$ 0.181 & 0.382 $\pm$ 0.182 & 0.389 $\pm$ 0.264 & 0.497 $\pm$ 0.278 & 0.390 $\pm$ 0.080 & \textbf{0.521 $\pm$ 0.261} \\
CRC & Overall survival (35; 17) & 0.685 $\pm$ 0.113 & \textbf{0.765 $\pm$ 0.161} & 0.479 $\pm$ 0.172 & 0.338 $\pm$ 0.135 & 0.504 $\pm$ 0.139 & 0.588 $\pm$ 0.073 \\
CRC & Disease-free survival (33; 9) & 0.363 $\pm$ 0.119 & 0.256 $\pm$ 0.222 & 0.413 $\pm$ 0.324 & 0.154 $\pm$ 0.145 & 0.364 $\pm$ 0.266 & \textbf{0.506 $\pm$ 0.241} \\
Lung & Overall survival (414; 229) & \textbf{0.584 $\pm$ 0.011} & 0.553 $\pm$ 0.034 & 0.553 $\pm$ 0.026 & 0.537 $\pm$ 0.040 & 0.574 $\pm$ 0.032 & 0.556 $\pm$ 0.019 \\
\bottomrule
\end{tabular}%
}
\caption{\textbf{Supplementary Table S7i | Cross-cohort patient-level time-to-event prediction.} Values are held-out Harrell c-index (mean $\pm$ s.d.) over identical five-fold patient splits. Every encoder used patient-mean representations, fold-internal standardization and principal-component reduction to at most eight dimensions, followed by the same fixed penalized Cox probe. METABRIC representations were restricted to 10,815 exact shared fields before patient aggregation. The GBM-only Brain analysis was not estimable because all 80 evaluable patients had an observed event. Uno IPCW concordance was evaluated as a secondary metric and retained FractalTME as the leading method for both METABRIC endpoints and Lung overall survival. Owing to small event counts and exploratory endpoint selection, the table is descriptive. Bold denotes the numerical maximum in each row.}
\label{tab:supp-downstream-survival-nonmetabric}
\end{table}

\begin{table}[!ht]
\centering
\small
\resizebox{\linewidth}{!}{%
\begin{tabular}{lrrrrrr}
\toprule
METABRIC endpoint (patients; positive) & FractalTME & ViT-MAE & CANVAS & ResNet-50 & KRONOS & VirTues \\
\midrule
ILC versus IDC histology (519; 47 ILC) & 0.542 $\pm$ 0.081 & 0.576 $\pm$ 0.075 & 0.649 $\pm$ 0.047 & 0.515 $\pm$ 0.066 & \textbf{0.665 $\pm$ 0.034} & 0.657 $\pm$ 0.050 \\
High cellularity (576; 291) & 0.528 $\pm$ 0.073 & 0.516 $\pm$ 0.031 & \textbf{0.536 $\pm$ 0.059} & 0.506 $\pm$ 0.044 & 0.524 $\pm$ 0.059 & 0.508 $\pm$ 0.054 \\
Stage III--IV versus I--II (590; 68) & 0.518 $\pm$ 0.045 & 0.493 $\pm$ 0.048 & 0.473 $\pm$ 0.031 & \textbf{0.520 $\pm$ 0.058} & 0.499 $\pm$ 0.062 & 0.511 $\pm$ 0.065 \\
\bottomrule
\end{tabular}%
}
\caption{\textbf{Supplementary Table S7j | Additional matched-field patient classification in METABRIC.} Values are mean balanced accuracy $\pm$ s.d. over identical five-fold patient splits. Each encoder was restricted to the same 10,815 fields, field representations were averaged within patient and the same fixed class-weighted ridge probe was used. These mixed rankings are reported for completeness and are not used to claim uniform superiority.}
\label{tab:supp-downstream-metabric-shared}
\end{table}

\clearpage
\subsection*{Supplementary Table S8. Survival-model diagnostics}

Proportional hazards were assessed with rank-time Schoenfeld-residual tests.
These tests evaluate each fitted coefficient rather than the scientific
importance of the covariate. The R exposure showed no evidence of
non-proportionality in any primary specification. Several adjustment terms did,
so the reported Cox coefficients should be interpreted as average hazard ratios
over the observed follow-up rather than necessarily constant effects at every
time point. Complete covariate-level statistics and within-model
Benjamini--Hochberg $q$ values are provided in Source Data.

\begin{table}[!ht]
\centering
\scriptsize
\setlength{\tabcolsep}{3pt}
\begin{tabular}{p{0.32\linewidth}rrccp{0.31\linewidth}}
\toprule
Endpoint and specification & $n$ & Events & R $p$ & P $p$ & Other terms with nominal $p<0.05$ \\
\midrule
OS, clinical except PAM50 + R + P & 587 & 285 & 0.840 & 0.072 & Age, ER and NPI \\
OS, full clinical + R + P & 587 & 285 & 0.733 & 0.038 & Age, ER, NPI and PAM50 HER2-enriched \\
OS, full clinical + R + P + LTME count & 587 & 285 & 0.733 & 0.046 & Age, ER, NPI and PAM50 HER2-enriched \\
RFS, full clinical + R + P + LTME count & 587 & 235 & 0.468 & 0.140 & ER and NPI \\
\bottomrule
\end{tabular}
\caption{\textbf{Supplementary Table S8a | Proportional-hazards diagnostics for the primary METABRIC models.} Values are two-sided Schoenfeld-residual test $p$ values. P had nominal $p<0.05$ in both OS models with PAM50. Neither R nor P passed the within-model multiplicity threshold ($q<0.05$). OS denotes overall survival and RFS recurrence-free survival.}
\label{tab:supp-ph-diagnostics}
\end{table}

\begin{table}[!ht]
\centering
\small
\begin{tabular}{lcccc}
\toprule
Treatment & \shortstack{Received /\\not received} & \shortstack{Max $|$SMD$|$\\before / after} & \shortstack{Trimmed-weight\\range} & \shortstack{ESS received /\\not received} \\
\midrule
Hormone therapy & 413 / 174 & 1.287 / 0.200 & 0.32--4.95 & 289.0 / 84.3 \\
Radiotherapy & 414 / 173 & 0.620 / 0.047 & 0.49--2.19 & 397.1 / 142.5 \\
Chemotherapy & 180 / 407 & 0.972 / 0.188 & 0.32--6.95 & 72.4 / 248.8 \\
\bottomrule
\end{tabular}
\caption{\textbf{Supplementary Table S8b | Inverse-probability-weight diagnostics.} Stabilized weights were estimated separately for each observed treatment and truncated at the empirical first and 99th percentiles. SMD denotes standardized mean difference and ESS effective sample size after weighting. Balance improved for all treatments but remained above 0.10 for hormone therapy and chemotherapy; propensity overlap was also limited in those analyses. These results reinforce that the treatment-stratified estimates are observational prognostic sensitivities and do not estimate causal treatment benefit. Complete propensity, weight and covariate-level balance diagnostics are provided in Source Data.}
\label{tab:supp-ipw-diagnostics}
\end{table}

\begin{table}[!ht]
\centering
\scriptsize
\setlength{\tabcolsep}{2.5pt}
\resizebox{\linewidth}{!}{%
\begin{tabular}{lllrrrrrr}
\toprule
Endpoint & Treatment & State & \shortstack{Adjusted interaction\\HR (95\% CI)} & $p$ & $q$ & \shortstack{Adjusted + IPW interaction\\HR (95\% CI)} & $p$ & $q$ \\
\midrule
OS & Hormone therapy & R & 1.32 (0.80--2.17) & 0.280 & 0.839 & 2.62 (1.54--4.45) & 0.00039 & \textbf{0.0024} \\
OS & Hormone therapy & P & 1.00 (0.59--1.70) & 0.992 & 0.992 & 0.91 (0.55--1.52) & 0.716 & 0.864 \\
OS & Radiotherapy & R & 1.13 (0.67--1.89) & 0.644 & 0.839 & 0.96 (0.59--1.57) & 0.874 & 0.874 \\
OS & Radiotherapy & P & 1.44 (0.87--2.38) & 0.154 & 0.839 & 1.47 (0.94--2.29) & 0.092 & 0.366 \\
OS & Chemotherapy & R & 1.12 (0.66--1.90) & 0.681 & 0.839 & 0.91 (0.45--1.83) & 0.792 & 0.864 \\
OS & Chemotherapy & P & 0.89 (0.50--1.59) & 0.699 & 0.839 & 1.23 (0.60--2.53) & 0.576 & 0.864 \\
RFS & Hormone therapy & R & 1.27 (0.73--2.21) & 0.396 & 0.839 & 3.53 (1.84--6.75) & 0.00014 & \textbf{0.0017} \\
RFS & Hormone therapy & P & 0.74 (0.42--1.32) & 0.312 & 0.839 & 0.89 (0.52--1.53) & 0.676 & 0.864 \\
RFS & Radiotherapy & R & 1.33 (0.73--2.40) & 0.347 & 0.839 & 1.15 (0.66--2.01) & 0.611 & 0.864 \\
RFS & Radiotherapy & P & 1.26 (0.71--2.22) & 0.424 & 0.839 & 1.41 (0.85--2.34) & 0.190 & 0.569 \\
RFS & Chemotherapy & R & 1.07 (0.62--1.85) & 0.809 & 0.883 & 0.90 (0.43--1.92) & 0.792 & 0.864 \\
RFS & Chemotherapy & P & 0.82 (0.46--1.47) & 0.505 & 0.839 & 0.81 (0.35--1.90) & 0.631 & 0.864 \\
\bottomrule
\end{tabular}%
}
\caption{\textbf{Supplementary Table S8c | Joint R/P treatment-interaction sensitivities for overall and recurrence-free survival.} Each row is the state-by-treatment coefficient from a model containing R, P, treatment, both state-by-treatment terms, age, clinical HER2 and ER, Nottingham Prognostic Index, lymph-node status and PAM50. The IPW model additionally used treatment-specific stabilized weights. Benjamini--Hochberg $q$ values were calculated across the 12 interactions separately within each model family. Only the R-by-hormone-therapy terms in the weighted models passed the correction for OS and RFS (bold $q$ values). Neither interaction passed correction in the unweighted models. These observational analyses do not establish a treatment benefit.}
\label{tab:supp-treatment-interactions}
\end{table}

\clearpage
\subsection*{Supplementary Table S9. Exploratory HER2 classification in METABRIC}

\begin{table}[!ht]
\centering
\small
\setlength{\tabcolsep}{4pt}
\begin{tabular}{lrrr}
\toprule
Metric & Full FractalTME & Nonrecursive & Difference \\
\midrule
Accuracy & $0.807 \pm 0.020$ & $0.797 \pm 0.038$ & $-0.010$ \\
Weighted F1 & 0.826 & 0.820 & $-0.006$ \\
Macro F1 & 0.647 & 0.645 & $-0.001$ \\
\bottomrule
\end{tabular}
\caption{\textbf{Supplementary Table S9 | Exploratory comparison of HER2 classification using frozen in64 embeddings.} We selected HER2 post hoc from the ER and HER2 reanalyses because the nonrecursive model scored lower on all three metrics. This selected example cannot establish an overall advantage across endpoints. We used 610 patients with known HER2 status (75 positive) and identical stratified five-fold patient splits for both models. We concatenated the within-patient mean and standard deviation of cell embeddings. In each training fold, we fitted the standardization, principal component analysis (50 components) and class-weighted logistic regression, then applied the fitted pipeline to held-out patients. Accuracy is the mean $\pm$ s.d. across folds. F1 scores are fold means. Differences are nonrecursive minus full, calculated before rounding. The patient set and readout differ from those in Supplementary Table S7b.}
\label{tab:supp-nonrecursive-lower}
\end{table}